\documentclass{article}
\usepackage{iclr2027_conference,times}
\iclrfinalcopy

\usepackage{amsmath,amsfonts,bm}

\def\Figref#1{Figure~\ref{#1}}

\def\Secref#1{Section~\ref{#1}}

\def\eqref#1{equation~\ref{#1}}
\def\Eqref#1{Equation~\ref{#1}}

\def\1{\bm{1}}

\def\rvv{{\mathbf{v}}}
\def\rvw{{\mathbf{w}}}
\def\rvx{{\mathbf{x}}}

\def\vone{{\bm{1}}}

\def\va{{\bm{a}}}

\def\ve{{\bm{e}}}

\def\vg{{\bm{g}}}

\def\vp{{\bm{p}}}

\def\vr{{\bm{r}}}
\def\vs{{\bm{s}}}

\def\vu{{\bm{u}}}

\def\vw{{\bm{w}}}
\def\vx{{\bm{x}}}
\def\vy{{\bm{y}}}
\def\vz{{\bm{z}}}

\def\eva{{a}}

\DeclareMathAlphabet{\mathsfit}{\encodingdefault}{\sfdefault}{m}{sl}
\SetMathAlphabet{\mathsfit}{bold}{\encodingdefault}{\sfdefault}{bx}{n}

\def\gK{{\mathcal{K}}}

\def\gT{{\mathcal{T}}}

\def\sR{{\mathbb{R}}}
\def\sS{{\mathbb{S}}}

\def\sV{{\mathbb{V}}}

\newcommand{\pdata}{p_{\rm{data}}}

\DeclareMathOperator{\Dir}{Dir}

\usepackage{hyperref}
\usepackage{url}
\usepackage{amsthm}
\usepackage{graphicx}
\usepackage{subcaption}
\usepackage{booktabs}
\usepackage{float}

\title{Generalized Dirichlet Flow Matching \\ 
A Generative Model for Discrete Data \\ Applied to Biology and Chemistry}

\author{ Yoann Boget \\
  University of Applied Sciences \\
  Western Switzerland (HES-SO)\\
  Department of Computer Science\\
  University of Geneva \\
  \texttt{yoann.boget@hes-so.ch} \\
  \And
  Alexandros Kalousis \\
    University of Applied Sciences \\
    Western Switzerland (HES-SO)\\
}

\newtheorem{proposition}{Proposition}

\begin{document}


\maketitle

\begin{abstract}
Dirichlet Flow Matching generates discrete data through integrating a vector field on the probability simplex. At finite step size, this incurs two approximations: an Euler discretization of the conditional flow and averaging conditional vector fields over the posterior. We show that neither is necessary. The exact conditional flow reduces to a Beta quantile map, which is faster to evaluate than the vector field and remains stable where the vector field collapses. Sampling an endpoint from the posterior and transporting toward it yields a sampler that preserves the per-position path marginals for any step size under the true posterior. This sampler belongs to a two-parameter design space of training-free samplers that also contains the deterministic transport map and the independent resampling. It also includes a corrector sampler on the simplex that contracts per-position errors. On DNA sequence design and molecular graph generation, a light corrector improves or matches on DFM on all benchmarks, with large gains on molecular graphs.
\end{abstract}

\section{Introduction}\label{sec:introduction}

Generative modeling of discrete data is an active area of machine learning research. 
Denoising-based models, such as diffusion and flow matching, generate all positions in parallel and refine them iteratively, which makes them attractive for data without a natural generation order, such as biological sequences, molecules, and graphs \citep{avdeyev23a, DirichletFlowMating, gdss, unsid}. 
Among the strategies developed to apply denoising methods to categorical data, operating directly on the probability simplex is particularly appealing. 
The simplex is the natural domain of categorical distributions, and processes defined on it avoid both the abrupt jumps of discrete-state processes and the redundant parameterizations or projection steps of Euclidean relaxations. 
\emph{Dirichlet Flow Matching} (DFM) \citep{DirichletFlowMating} follows this approach with Dirichlet-distributed conditional probability paths.

DFM samples by integrating a vector field on the simplex. At any finite step size, this incurs two approximations: an Euler step, which is a first-order approximation of the conditional flow, and averaging the conditional vector fields over the posterior, which replaces a random displacement toward an endpoint drawn from the posterior, with its mean. 
We show that neither approximation is necessary. 
Since the coordinate of the target category is Beta-distributed along the Dirichlet conditional path, and independent of the relative proportions of the other categories, the exact flow of DFM's conditional vector field reduces to a Beta quantile map. 
Committing to an endpoint drawn from the posterior and transporting toward it with this map yields a sampler, which we call \emph{commit-and-map} (C\&M), that preserves the per-position path marginals for any step size under the true posterior.

Although these approximations have little direct effect on sample quality, removing them has two benefits. First, the quantile map only requires a Beta CDF and its inverse, instead of the derivative of the regularized incomplete Beta function, which is costly to evaluate and numerically unstable as the path concentrates. 
Sampling is thus faster and remains stable where the vector field collapses. 
Second, committing to an endpoint opens a design space of samplers that share a single trained denoiser. 
A first axis, $\lambda$, interpolates between committing to a target (C\&M) and averaging as DFM, which we call \emph{average-and-map} (A\&M), which averages over the posterior as DFM does, but with the quantile map. 
A second axis, $\eta$, interpolates, given a sampled target category, between the deterministic map (C\&M) and the independent re-noising, which we call \emph{commit-and-renoise} (C\&R). C\&R renoises the sampled endpoint independently of the current state, as UNSID does \citep{unsid}. 
This axis relies on a Beta--Gamma thinning identity and preserves the conditional path for every $\eta$.

Each thinning step acts as a \emph{corrector} that contracts the per-position discrepancy between the sampler's law and the conditional path, but also erases part of the dependencies between positions, so that $\eta$ trades error correction against coherence across positions. 
Empirically, we show that a light corrector improves on DFM on all five benchmarks without retraining.

We summarize our main contributions as follows:
\begin{itemize}
    \item We show that the exact flow of DFM's conditional vector field is a Beta quantile map, which removes the Euler approximation, is faster to evaluate, and remains stable where the vector field collapses. By also committing to a sampled endpoint, C\&M preserves the per-position path marginals for any step size under the true posterior (Section~\ref{sec:exact-dfm}).
    \item We introduce Generalized Dirichlet Flow Matching (GDFM), a two-parameter design space of training-free samplers that contains A\&M ($\lambda = \infty$, $\eta = 0$), C\&M ($\lambda = 0$, $\eta = 0$), and C\&R ($\lambda = 0$, $\eta = 1$). Along the $\eta$ axis, a Beta-thinning corrector preserves the conditional path exactly, and we prove that it contracts per-position errors (Section~\ref{sec:generalized-kernels}).
    \item On DNA sequence design and molecular graph generation, we show that the quantile map is faster and more stable than the vector field, and that a light corrector matches or improves on DFM on all benchmarks, with the largest gains on molecular graphs (Section~\ref{sec:experiments}).
\end{itemize}

\section{Background}\label{sec:background}

\subsection{Notation}\label{sec:notation}

We consider discrete data given as sequences of $L$ categorical variables, each taking one of $K$ categories. 
Category $k \in \{1,\dots,K\}$ is represented by the standard basis vector $\ve_k \in \{0,1\}^K$, a vertex of the probability simplex $\sS_K = \{\vx \in \sR^K : x_i \ge 0,\ \sum_{i=1}^K x_i = 1\}$.
Each point $\vx \in \sS_K$ represents a categorical distribution, whose $i$-th coordinate $x_i$ is the probability of category $i$. 
We denote sequences by $\rvx = (\rvx^\ell)_{\ell=1}^L \in \sS_K^L$, with superscripts indexing positions, and clean data lie at the vertices, $\rvx_1 \in \{\ve_1,\dots,\ve_K\}^L$. 
For a single position, we write $x_{t,i}$ for the $i$-th coordinate of $\rvx_t$.

As in flow matching \citep{lipman2022flow} (Appendix~\ref{sec:fm_background}), time runs from noise at $t=0$ to data at $t=1$, and sampling proceeds through transitions from $\rvx_t$ to $\rvx_{t+h}$ with step size $h>0$. 
We write $\Dir(\va)$ for the Dirichlet distribution with concentration $\va \in \sR_{>0}^K$, $\mathrm{Beta}(a,b)$ for the Beta distribution, $\Gamma(a)$ for the Gamma distribution with shape $a$ and unit rate, and $I_x(a,b)$ for the regularized incomplete Beta function, i.e., the CDF of $\mathrm{Beta}(a,b)$ evaluated at $x$. 
Finally, $\vone_K$ denotes the all-ones vector of $\sR^K$.

\subsection{Related Work}\label{sec:related_works}

Denoising models for discrete data fall into three main families: discrete-state processes, continuous relaxations, and simplex-based processes.

\emph{Discrete-state processes}, such as D3PM \citep{discdiff_austin}, its continuous-time extension \citep{discdiff_campbell}, and discrete flow matching \citep{Discrete_FlowMatching_campbell, discrete_flow_matching_gat}, inject discrete noise and model transitions directly between states.
Denoising thus proceeds through abrupt jumps, each of which may drastically alter the structure of the generated instance.

\emph{Continuous relaxations} embed discrete variables into Euclidean space, using, e.g., logistic-normal mappings \citep{floto2023, han_ssd, simplex_euclidean}, binary-bit encodings \citep{analog_bit}, or vector fields constrained to terminate on the simplex \citep{CatFlow}, and recover valid categorical distributions through projection or renormalization. 
They either introduce a redundant dimension, since the simplex has only $K-1$ degrees of freedom, or rely on projection steps whose effect on the resulting distribution is hard to characterize, precluding explicit, interpretable probability paths over categorical distributions.

\emph{Simplex-based processes} define the noising process directly on the simplex, the natural relaxation for categorical distributions. 
Existing constructions use, for example, the Gamma--Dirichlet correspondence \citep{richemond2022}, a stick-breaking scheme \citep{avdeyev23a}, or the Fisher--Rao geometry of the simplex \citep{fischer_flow, statistical_manifold_fischer}. 
Although some of these processes converge to a Dirichlet distribution, their intermediate states are not Dirichlet-distributed, which sacrifices the analytical tractability of a fully Dirichlet path. To the best of our knowledge, Dirichlet Flow Matching (DFM) \citep{DirichletFlowMating}, Unrestrained Simplex Denoising (UNSID) \citep{unsid}, and Simplex Diffusion Models (SDM) \citep{SDM} are the only methods that define an explicitly Dirichlet probability path, with closed-form marginals throughout the trajectory.

Our contribution also relates to corrector samplers \citep{scorebased_song_corrector_sampling} developed for continuous and discrete denoising models. 
DDIM \citep{DDIM} tunes stochasticity without changing the marginals, and \citet{emd_churn_karras} show that moderate churn corrects accumulated errors, whereas too much degrades samples. 
Corrector and remasking steps play a similar role in discrete-state models \citep{discdiff_campbell, remdm, SID}. 

\subsection{Dirichlet Denoising Models}\label{sec:ddm}

We call \emph{Dirichlet Denoising Models} the methods that define a Dirichlet probability path on the simplex and generate data by following it from noise to data. They are characterized by two components: a conditional probability path, and a conditional transition, which a learned denoiser combines across candidate endpoints.

\paragraph{Probability paths.}
Given a clean sequence $\rvx_1 \sim \pdata$, a conditional probability path $q_t(\rvx_t \mid \rvx_1)$, for $t \in [0,1]$, interpolates between a noise distribution $q_0$ at $t=0$ and a distribution concentrated on $\rvx_1$ at $t=1$. All methods considered here factorize the path across positions,
\begin{equation}\label{eq:factorized-path}
  q_t(\rvx_t \mid \rvx_1) = \prod_{\ell=1}^{L} q_t\bigl(\rvx_t^{\ell} \mid \rvx_1^{\ell}\bigr),
\end{equation}
so that it suffices to specify the path for a single position. We then omit the superscript $\ell$ and write $\rvx_t \in \sS_K$ and $\rvx_1 = \ve_i$.

\citet{DirichletFlowMating} showed that the linear interpolant of standard flow matching, $\rvx_t = t\,\ve_i + (1-t)\,\rvx_0$ with $\rvx_0$ uniform on $\sS_K$, is ill-suited to the simplex: for $t > 0$, $q_t(\cdot \mid \ve_i)$ is supported only on the sub-simplex $\{\vx \in \sS_K : x_i \ge t\}$, at whose boundary its density is discontinuous (Appendix~\ref{ap:dfm}). DFM instead defines the path directly as a Dirichlet distribution that concentrates on the target vertex,
\begin{equation}\label{eq:dfm-path}
  q_t(\rvx_t \mid \ve_i) = \Dir\bigl(\rvx_t;\ \vone_K + \alpha_t \ve_i\bigr),
\end{equation}
where the schedule $\alpha_t$ increases from $\alpha_0 = 0$, at which the path is uniform, to $\alpha_t \to \infty$ as $t \to 1$, at which it collapses onto $\ve_i$. In practice, sampling stops at a finite concentration. Following the DFM implementation, we write $\alpha_{\max}$ for the final value of the Beta parameter $1 + \alpha_t$. UNSID can in principle accommodate arbitrary paths, but relies in practice on the same Dirichlet paths or mixtures thereof. SDM generalizes \Eqref{eq:dfm-path} to
\begin{equation}\label{eq:sdm-path}
  q_t(\rvx_t \mid \ve_i) = \Dir\Bigl(\rvx_t;\ c_t\bigl(\gamma_t\,\ve_i + (1-\gamma_t)\,\bm{\pi}\bigr)\Bigr),
\end{equation}
where $c_t > 0$ is the total concentration, $\gamma_t \in [0,1)$ the weight of the target vertex, and $\bm{\pi} \in \sS_K$ a base distribution with positive entries. DFM's path is recovered with $\bm{\pi} = \vone_K/K$ and $c_t = K/(1-\gamma_t)$, i.e., $\alpha_t = K\gamma_t/(1-\gamma_t)$.

\paragraph{Conditional transitions.}
Sampling starts from $\rvx_0 \sim q_0$ and proceeds step by step toward $t = 1$. If the endpoint were known, it would suffice to follow a \emph{conditional transition} $p_{t+h}(\rvx_{t+h} \mid \rvx_t, \rvx_1)$ that maps $q_t(\cdot \mid \rvx_1)$ onto $q_{t+h}(\cdot \mid \rvx_1)$. Since the endpoint is unknown, a denoiser $P^\theta_t$ is trained to approximate, for each position $\ell$, the posterior $P_t(\rvx_1^\ell = \ve_i \mid \rvx_t)$ of the $K$ categories given the entire sequence $\rvx_t$, abbreviated $P_t(\ve_i \mid \rvx_t)$. Positions are then updated independently given $\rvx_t$, each by mixing the conditional transitions according to its posterior:
\begin{equation}\label{eq:mixture-kernel}
  p_{t+h}(\rvx_{t+h}^\ell \mid \rvx_t) = \sum_{i=1}^{K} P_t(\rvx_1^\ell = \ve_i \mid \rvx_t)\; p_{t+h}(\rvx_{t+h}^\ell \mid \rvx_t^\ell, \ve_i).
\end{equation}
In practice, $P_t$ is replaced by $P^\theta_t$. UNSID and SDM sample from \Eqref{eq:mixture-kernel} by drawing an endpoint, whereas DFM averages the conditional vector fields, so that its update is not of this form.

\emph{DFM} follows the deterministic flow of a conditional vector field (Appendix~\ref{ap:dfm}), which is costly to evaluate and numerically unstable in single precision when the path is concentrated and $x_i$ is small (Appendix~\ref{ap:dfm-instability}). 
DFM averages these fields under the posterior to obtain the marginal vector field $v_t(\rvx)$, which it integrates with an Euler scheme, $\rvx_{t+h} = \rvx_t + h\, v_t(\rvx_t)$.
\emph{UNSID} assumes that $\rvx_{t+h}$ is conditionally independent of $\rvx_t$ given the endpoint, so that $p_{t+h}(\rvx_{t+h} \mid \rvx_t, \rvx_1) = q_{t+h}(\rvx_{t+h} \mid \rvx_1)$. 
Each step thus draws an endpoint from the denoiser and renoises it, and $\rvx_{t+h}$ depends on $\rvx_t$ only through the posterior. In our terminology, UNSID is commit-and-renoise (C\&R).
\emph{SDM} retains part of $\rvx_t$ through a churn parameter $\kappa \in [0,1]$. For $\kappa = 1$, nothing is retained, and SDM reduces to C\&R. 
For $\kappa = 0$ and a constant concentration $c_t(1-\gamma_t)$ on the base distribution, as in DFM's path, $\rvx_{t+h}$ is drawn at random on the segment between $\rvx_t$ and $\ve_i$. 
The transition becomes deterministic only as this concentration grows to infinity, where it reduces to the conditional flow of the linear interpolant. 
The SDM family therefore does not contain DFM's deterministic flow (Appendix~\ref{ap:SDM}).

These methods differ along two axes: whether the endpoint is sampled or averaged over, and how strongly $\rvx_{t+h}$ is coupled to $\rvx_t$ once the endpoint is fixed. 
Section~\ref{sec:generalized-kernels} introduces samplers along both axes. 
It implements the second axis as a corrector applied after the exact transport, which preserves the Dirichlet path and, unlike SDM, reduces to the exact conditional transport map when no correction is applied.

\section{Exact Conditional Transport}\label{sec:exact-dfm}

At any finite step size, DFM's update incurs two approximations: an Euler discretization of the conditional flow, and an averaging of the conditional vector fields over the posterior. 
We first isolate these two approximations (Section~\ref{sec:approximations}). 
We then show that the Dirichlet conditional path reduces to a single Beta-distributed coordinate (Section~\ref{sec:preliminaries}), which yields its exact conditional transport in closed form (Section~\ref{sec:exact-flow}), and we remove the averaging by committing to an endpoint drawn from the posterior (Section~\ref{sec:exact-sampling}).

\subsection{Two Approximations in DFM Sampling}\label{sec:approximations}

For a fixed endpoint $\ve_i$, let $\psi^t_{t+h}(\cdot \mid \ve_i)$ denote the conditional transport map from time $t$ to $t+h$ corresponding to DFM's conditional vector field $u_t(\cdot \mid \ve_i)$.
Given $\rvx_t$ and an endpoint $\rvx_1 \sim P_t(\cdot \mid \rvx_t)$ drawn from the posterior, the transport toward $\rvx_1$ decomposes as
\begin{equation}\label{eq:error-decomp}
    \psi^t_{t+h}(\rvx_t \mid \rvx_1)
    = \rvx_t + \underbrace{h\,v_t(\rvx_t)}_{\text{DFM step}}
    + \underbrace{h\bigl(u_t(\rvx_t\mid\rvx_1)-v_t(\rvx_t)\bigr)}_{\text{aggregation error}}
    + \underbrace{O(h^2)}_{\text{Euler error}},
\end{equation}
where $v_t$ is the marginal vector field. The DFM update thus makes two approximations.

For a fixed endpoint, the Euler step only retains the first-order term of the Taylor expansion of the flow map,
\begin{equation}\label{eq:cond-taylor}
    \psi^t_{t+h}(\rvx_t \mid \ve_i) = \rvx_t + h\,u_t(\rvx_t\mid\ve_i) + O(h^2).
\end{equation}
The induced error is deterministic, of order $h^2$ per step, and defined per endpoint. Moreover, evaluating $u_t$ requires the derivative of the regularized incomplete Beta function with respect to its first parameter, which is costly and numerically unstable (Appendix~\ref{ap:dfm-instability}).

Independently of the discretization, DFM averages the conditional updates over endpoints. Let $\rvx_{t+h} := \psi^t_{t+h}(\rvx_t \mid \rvx_1)$, with $\rvx_1 \sim P_t(\cdot \mid \rvx_t)$, be the committed update, and $\bar\rvx_{t+h} := \sum_{i=1}^{K} P_t(\ve_i \mid \rvx_t)\,\psi^t_{t+h}(\rvx_t \mid \ve_i)$ the averaged one. 
Their difference, the aggregation error $\bm{\varepsilon}_{t,h} := \rvx_{t+h} - \bar\rvx_{t+h}$, is the first-order term of \Eqref{eq:error-decomp}. Since it has zero mean, $\mathbb{E}[\bm{\varepsilon}_{t,h} \mid \rvx_t] = \bm{0}$, averaging keeps the mean of the committed update but discards its spread. 

Both approximations vanish as $h \to 0$ and have little direct effect on sample quality, as Section~\ref{sec:experiments} confirms. Instead, we introduce an exact transport map that speeds up sampling and improves numerical stability, and we propose a new sampler that opens the sampling design space of Section~\ref{sec:generalized-kernels}.

\subsection{A Univariate Reduction of the Conditional Path}\label{sec:preliminaries}

We adopt the generalized Dirichlet path of SDM \citep{SDM} with $c_t = c/(1-\gamma_t)$ for a fixed concentration $c > 0$, which yields
\begin{equation}\label{eq:general-path}
    q_t(\rvx_t \mid \ve_i) = \Dir\bigl(\rvx_t;\ \alpha_t \ve_i + c\,\bm{\pi}\bigr),
    \qquad \alpha_t = \frac{c\,\gamma_t}{1-\gamma_t}.
\end{equation}
It reduces to DFM's path for $c = K$ and $\bm{\pi} = \vone_K/K$. 
By the aggregation and neutrality properties of the Dirichlet distribution, the target coordinate is Beta-distributed and independent of the position of $\rvx_t$ on the face opposite to $\ve_i$:
\begin{equation}\label{eq:beta-decomposition}
    x_{t,i} \sim \mathrm{Beta}\bigl(\alpha_t + c\pi_i,\ c(1-\pi_i)\bigr),
    \qquad
    \frac{\rvx_{t,-i}}{1 - x_{t,i}} \sim \Dir(c\,\bm{\pi}_{-i}).
\end{equation}
The whole time dependence of the path is thus carried by the single coordinate $x_{t,i}$. The other coordinates are obtained by rescaling a time-independent point on the opposite face.

\subsection{Exact Conditional Transport}\label{sec:exact-flow}

\begin{figure}[htbp]
    \begin{subfigure}[b]{0.32\textwidth}
        \centering
        \includegraphics[width=\textwidth]{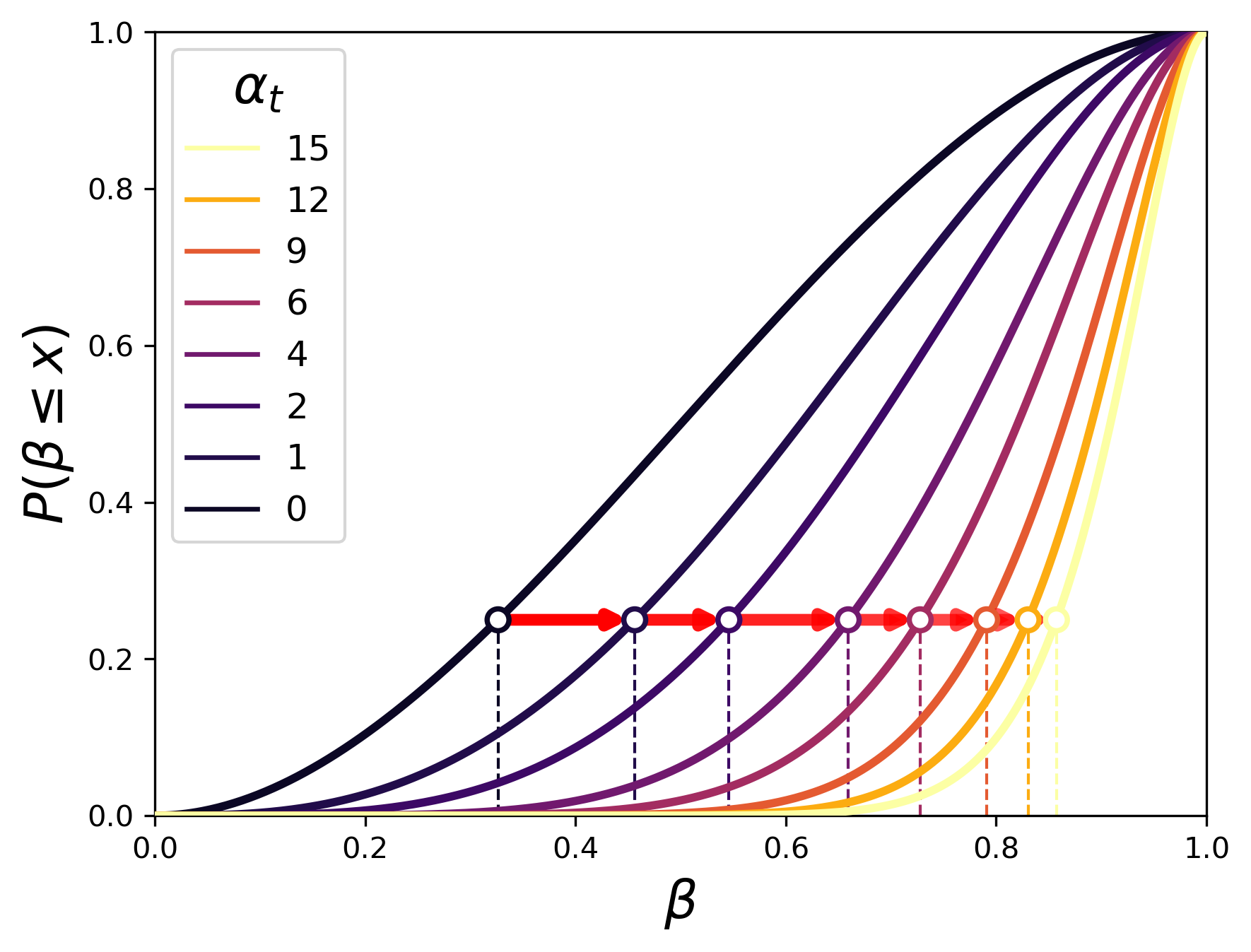}
        \caption{CDFs of $x_{t,i}$}
    \end{subfigure}
    \hfill
    \begin{subfigure}[b]{0.32\textwidth}
        \centering
        \includegraphics[width=\textwidth]{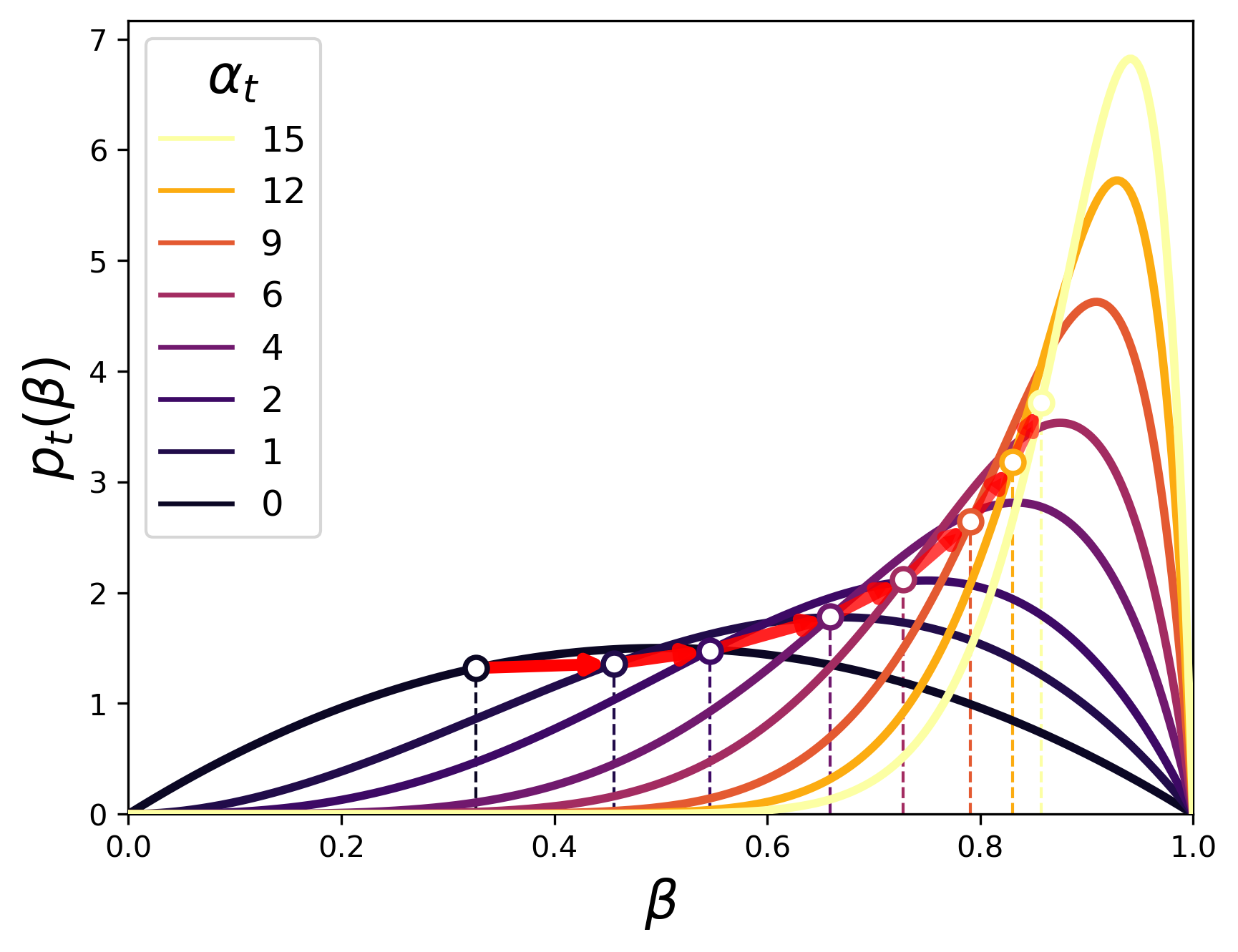}
        \caption{Densities of $x_{t,i}$}
    \end{subfigure}
    \hfill
    \begin{subfigure}[b]{0.32\textwidth}
        \centering
        \includegraphics[width=\textwidth]{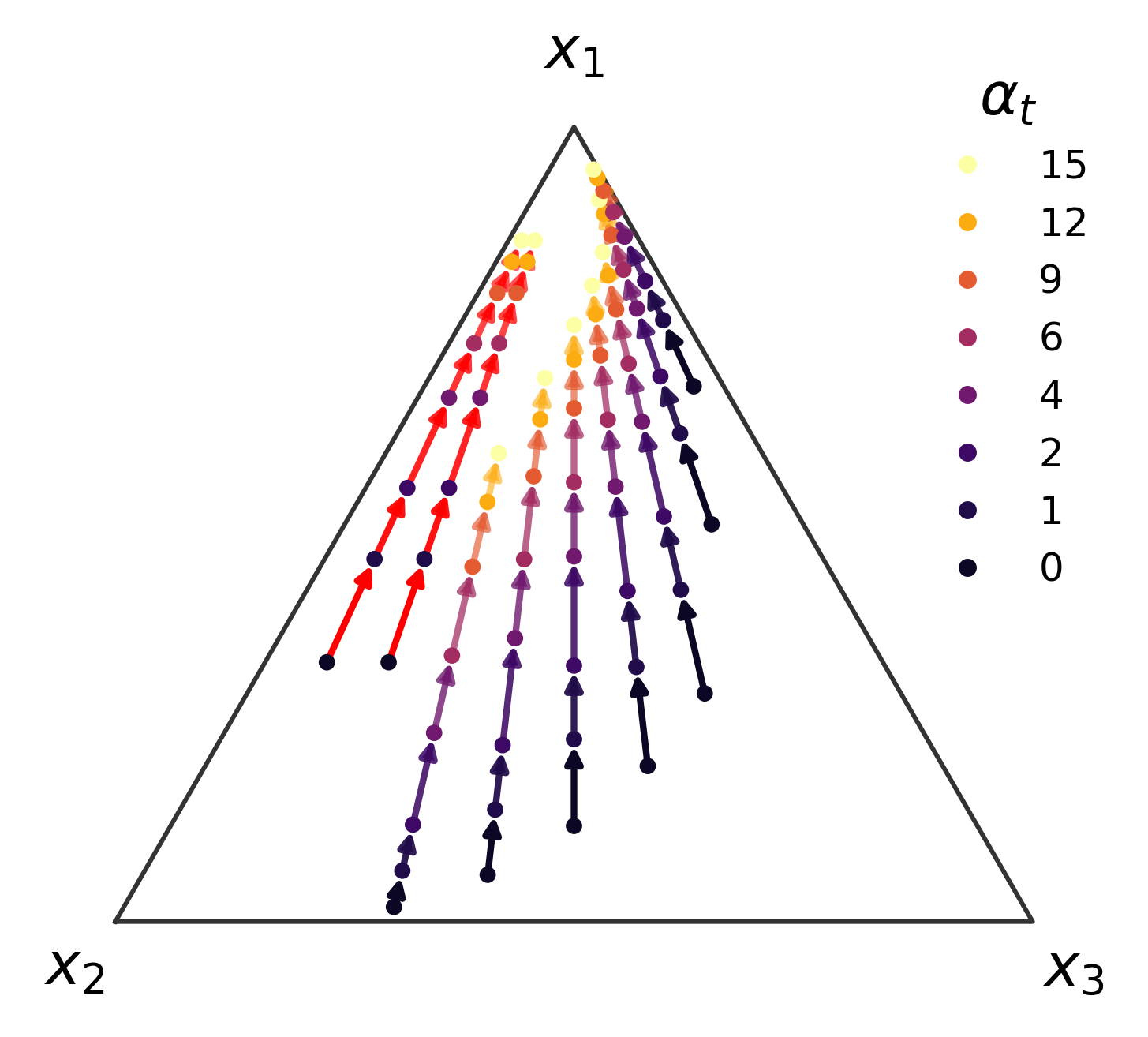}
        \caption{Transport on the simplex}
    \end{subfigure}
    \caption{Beta quantile map for $K = 3$. (a)~CDFs and (b)~densities of the target coordinate $x_{t,i} \sim \mathrm{Beta}(1+\alpha_t, K-1)$ for increasing $\alpha_t$; the red arrows transport the $0.25$-quantile from one value of $\alpha_t$ to the next. (c)~Corresponding trajectories on the simplex, which move along straight lines toward $\ve_i$, from several initial points.}
    \label{fig:main_figure}
\end{figure}

Let $F_t$ denote the CDF of $x_{t,i}$, i.e., $F_t(y) = I_y\bigl(\alpha_t + c\pi_i,\ c(1-\pi_i)\bigr)$. Instead of integrating the vector field, we use the reduction of \Eqref{eq:beta-decomposition} and transport $x_{t,i}$ alone, with the Beta quantile map:
\begin{equation}\label{eq:cond-flow-map}
    G^t_{t+h} := F^{-1}_{t+h} \circ F_{t}.
\end{equation}
We then rescale the other coordinates proportionally (\Figref{fig:main_figure}).

\begin{proposition}\label{prop:exact-flow}
The conditional transport map $\psi^t_{t+h}$ defined by
\begin{equation}\label{eq:flow-map-def}
  \bigl[\psi^t_{t+h}(\vx \mid \ve_i)\bigr]_i = G^t_{t+h}(x_i),
  \qquad
  \bigl[\psi^t_{t+h}(\vx \mid \ve_i)\bigr]_j = \frac{1 - G^t_{t+h}(x_i)}{1 - x_i}\, x_j,
  \quad j \ne i,
\end{equation}
pushes $q_t(\cdot \mid \ve_i)$ onto $q_{t+h}(\cdot \mid \ve_i)$ for any step size $h$, and thus generates the conditional path of \Eqref{eq:general-path}. Moreover, it is the transport map of DFM's conditional vector field $u_t(\cdot \mid \ve_i)$, extended to the generalized path.
\end{proposition}

Section~\ref{sec:experiments} shows that it is faster than the vector field and remains stable where the vector field collapses.

\subsection{Commit-and-Map}\label{sec:exact-sampling}

We circumvent the averaging approximation by committing to an endpoint drawn from the posterior and transporting toward it. At each position, \emph{commit-and-map} (C\&M) applies the transition kernel
\begin{equation}\label{eq:exact-sampler}
    p_{t+h}(\rvx_{t+h} \mid \rvx_t) = \sum_{i=1}^{K} P_t(\ve_i \mid \rvx_t)\,\delta\bigl(\rvx_{t+h} - \psi^t_{t+h}(\rvx_t \mid \ve_i)\bigr).
\end{equation}
Under the true posterior, \Eqref{eq:exact-sampler} preserves the per-position path marginals for \emph{any} step size: each sample commits to a single conditional path and follows it exactly. 
The only remaining approximation comes from the posterior model, including its factorization across positions.
C\&M is a new sampler, which does not belong to the sampler classes defined by DFM, UNSID, or SDM (Appendix~\ref{ap:related_work_detailed}). 
By contrast, average-and-map (A\&M) applies the same transport map but keeps the averaging, and commit-and-renoise (C\&R) also commits to an endpoint drawn from the posterior like C\&M, but renoises it independently of $\rvx_t$.

\section{Generalized Dirichlet Flow Matching}\label{sec:generalized-kernels}

Commit-and-map is one point of a two-parameter family of samplers, all of which share the same trained denoiser. The two parameters correspond to the two axes identified in Section~\ref{sec:ddm}: whether the endpoint is sampled or averaged over (Section~\ref{sec:lambda-dial}), and how strongly $\rvx_{t+h}$ is coupled to $\rvx_t$ once the endpoint is fixed (Section~\ref{sec:corrector}). Along the second axis, samplers keep the form of \Eqref{eq:mixture-kernel}, and we write $\gK(\cdot \mid \rvx_t, \ve_i)$ for their conditional transition. Such a sampler is marginal-preserving whenever $\gK$ maps the conditional path at time $t$ onto the one at time $t+h$:
\begin{equation}\label{eq:marginal-preservation}
    \int q_{t}(\rvx_t \mid \ve_i)\, \gK(\rvx \mid \rvx_t, \ve_i)\,\mathrm{d}\rvx_t = q_{t+h}(\rvx \mid \ve_i), \qquad i = 1,\dots,K.
\end{equation}

\subsection{Sampling versus Averaging}\label{sec:lambda-dial}

The first axis interpolates between committing to a single endpoint and averaging over the posterior via
\begin{equation}\label{eq:lambda-dial}
    \rvx_{t+h} = \sum_{i=1}^{K} w_i\, \psi^{t}_{t+h}(\rvx_t\mid \ve_i),
    \qquad
    \rvw \sim \Dir(\lambda\, \vp),
    \qquad \vp = P_t(\cdot \mid \rvx_t),
\end{equation}
with $\lambda \in [0,\infty]$. Since $\mathbb{E}[\rvw] = \vp$, $\lambda$ only sets how concentrated the weights are around their mean. As $\lambda \to 0$, $\rvw$ becomes one-hot, which recovers C\&M; as $\lambda \to \infty$, $\rvw \to \vp$, which recovers A\&M.

\subsection{Corrector sampling via Beta thinning}
\label{sec:corrector}

The second axis keeps the committed endpoint ($\lambda = 0$) and relaxes the deterministic transport. A churn parameter $\eta \in [0,1]$ interpolates between C\&M ($\eta = 0$), whose conditional transition is the transport map, and C\&R ($\eta = 1$), whose conditional transition is $\gK = q_{t+h}(\cdot \mid \ve_i)$. To do so, we compose the transport map with a \emph{corrector}: a Markov kernel that leaves the conditional path invariant and, on average, refreshes a fraction $\eta$ of the state.

\paragraph{Beta-thinning corrector.}
Let $\va_t$ denote the concentration of $q_t(\cdot \mid \ve_i)$, and $\Gamma(a)$ the Gamma distribution with shape $a$ and unit rate. Given $\rvx \in \sS_K$, the corrector $\gT^{t}_\eta$ at time $t$ lifts $\rvx$ to Gamma variables, keeps a Beta-thinned fraction $1-\eta$ of each, and resamples the remainder:
\begin{equation}\label{eq:thinning}
  g \sim \Gamma\Bigl(\textstyle\sum_{j} {\eva_{t}}_j\Bigr),\quad
  y_j = g\,x_j,\quad
  b_j \sim \mathrm{Beta}\bigl((1-\eta){\eva_{t}}_j,\ \eta{\eva_{t}}_j\bigr),\quad
  z_j \sim \Gamma(\eta{\eva_{t}}_j),
\end{equation}
with all variables drawn independently, and
\begin{equation}\label{eq:thinning-normalize}
  \gT^{t}_\eta(\rvx)_j = \frac{b_j y_j + z_j}{\sum_{k=1}^{K} (b_k y_k + z_k)}.
\end{equation}
If $\rvx \sim \Dir(\va_t)$, then $y_j \sim \Gamma({\eva_{t}}_j)$ independently across $j$. By the Beta--Gamma thinning identity, $b_j y_j \sim \Gamma\bigl((1-\eta){\eva_{t}}_j\bigr)$, so that $b_j y_j + z_j \sim \Gamma({\eva_{t}}_j)$ independently across $j$, and normalizing returns a $\Dir(\va_t)$ variate. The corrector therefore leaves $q_t(\cdot \mid \ve_i)$ invariant for every $\eta$. At $\eta = 0$, $b_j = 1$ and $z_j = 0$, so $\gT^{t}_0$ is the identity; at $\eta = 1$, $b_j = 0$, so $\gT^{t}_1(\rvx) \sim \Dir(\va_t)$ independently of $\rvx$.

\paragraph{Predictor--corrector kernel.}
Each step applies the transport map as a \emph{predictor} and the thinning as a \emph{corrector}, in the spirit of predictor--corrector sampling \citep{scorebased_song_corrector_sampling}:
\begin{equation}\label{eq:pc-kernel}
  \rvx_{t+h} = \gT^{t+h}_\eta\bigl(\psi^t_{t+h}(\rvx_t \mid \ve_i)\bigr),
  \qquad \text{i.e.,}\quad \gK_\eta = \gT^{t+h}_\eta \circ \psi^t_{t+h}.
\end{equation}
Since $\psi^t_{t+h}$ pushes $q_t(\cdot\mid\ve_i)$ onto $q_{t+h}(\cdot\mid\ve_i)$ (Proposition~\ref{prop:exact-flow}), and $\gT^{t+h}_\eta$ leaves the latter invariant, $\gK_\eta$ satisfies \Eqref{eq:marginal-preservation} for every $\eta \in [0,1]$ and every step size. Like the $\eta$ of DDIM \citep{DDIM}, the churn parameter thus tunes stochasticity without altering the marginals. Note that $\eta$ is the fraction refreshed at each step, so that its overall effect grows with the number of steps.

\paragraph{Error contraction.}
The two stages play distinct roles with respect to errors. The predictor is a bijection of the interior of $\sS_K$: it carries any discrepancy between the sampler's law and the path law forward, without changing its total-variation norm. The corrector instead pulls any law toward its invariant one, so that each step with $\eta > 0$ contracts this discrepancy. Errors accumulated from an imperfect posterior are thus re-absorbed into the model's own path rather than carried forward.

\begin{proposition}[Error contraction]\label{prop:contraction}
Fix the endpoint $\ve_i$ of a position. Whatever the law $\mu_t$ of $\rvx_t$, one step of \Eqref{eq:pc-kernel} returns a law $\mu_{t+h}$ that is no farther from the conditional path, in total variation:
\begin{equation*}
    \|\mu_{t+h} - q_{t+h}(\cdot\mid\ve_i)\|_{\mathrm{TV}} \;\le\; (1 - \varepsilon_\eta)\, \|\mu_t - q_t(\cdot\mid\ve_i)\|_{\mathrm{TV}},
\end{equation*}
where $\varepsilon_\eta \in [0,1]$ depends only on $\eta$ and on the path at time $t+h$, with $\varepsilon_\eta > 0$ for $\eta > 0$ and $\varepsilon_1 = 1$. For $\eta = 0$, the inequality is an equality.
\end{proposition}
This contraction, however, only holds per position. 
The corrector renoises each position independently, toward the conditional path of an endpoint that is itself drawn independently across positions. 
It thus also erases part of the dependencies between positions that $\rvx_t$ has accumulated along the trajectory, and more so as $\eta$ grows. 
The parameter $\eta$ therefore trades error correction against the preservation of these dependencies.

\paragraph{Design space.}
We call the resulting family of samplers \emph{Generalized Dirichlet Flow Matching} (GDFM). 
Several existing and new samplers are points in this space. 
DFM's update, with the quantile transport map (which we call DFM-QM, as opposed to DFM-VF, which denotes vector-field integration), lies at $(\lambda = \infty, \eta = 0)$. The exact-flow sampler of \Eqref{eq:exact-sampler} lies at $(\lambda = 0, \eta = 0)$, and UNSID at $(\lambda = 0, \eta = 1)$. Outside the axes ($\lambda, \eta > 0$), the sampler is not exact even in continuous time, and its performance degrades quickly (Appendix~\ref{ap:result_off_axes}). Since all these samplers rely on the same posterior, a single trained denoiser gives access to the whole design space.

\paragraph{Design space.}
We call the resulting family of samplers \emph{Generalized Dirichlet Flow Matching} (GDFM). It contains A\&M at $(\lambda = \infty, \eta = 0)$, C\&M at $(\lambda = 0, \eta = 0)$, and C\&R, i.e., the sampler of UNSID, at $(\lambda = 0, \eta = 1)$. DFM's original sampler coincides with A\&M to first order (Section~\ref{sec:approximations}). Away from the axes ($\lambda, \eta > 0$), the sampler is not marginal-preserving, even in continuous time, and its performance degrades quickly (Appendix~\ref{ap:result_off_axes}). Since all these samplers rely on the same posterior, a single trained denoiser gives access to the whole design space.

\section{Experiments}\label{sec:experiments}

We evaluate the samplers of Section~\ref{sec:generalized-kernels} in three steps. We first compare the quantile map with DFM's vector field on sample quality, numerical stability, and sampling time (Section~\ref{sec:exp-vf-qm}). We then explore the design space by varying $\eta$ and $\lambda$ (Section~\ref{sec:exp-ablation}). Finally, we compare the best configuration with the other Dirichlet samplers (Section~\ref{sec:exp-comparison}).

On DNA, we use the pretrained models of \citet{DirichletFlowMating} for promoter design, evaluated by the MSE between the \textsc{Sei}-predicted \citep{chen2022sei} regulatory activities of generated and reference sequences, and for unconditional enhancer generation on fly brain \citep{janssens2022deepflybrain} and melanoma \citep{atak2021deepmel2} cells, evaluated by the Fr\'echet Biological Distance (FBD). On molecular graphs, we train one denoiser on each of QM9 \citep{ramakrishnan_quantum_2014} and ZINC250K \citep{zinc}, based on the architecture of \citet{unsid}; on QM9, the denoiser takes sufficient statistics as input, so that it can be used with any schedule (Appendix~\ref{ap:protocols}). We report the Fr\'echet ChemNet Distance (FCD) \citep{fcd}, the NSPDK MMD \citep{nspdk}, the PolyGraph Discrepancy (PGD) \citep{polygraph}, and the percentage of invalid molecules. All metrics are lower-is-better. We use $100$ function evaluations (NFE) on DNA, with a uniform grid in the concentration up to $\alpha_{\max}$ ($32$ for promoter design, $8$ for enhancers), and $128$ on molecules, with the logarithmic schedule $\alpha_t = -a\log(1-t)$ of \citet{unsid} ($a = 3$ on QM9, $a = 6$ on ZINC250K). On each dataset, all samplers share the same denoiser, so performance differences reflect sampling alone.  Details are given in Appendix~\ref{ap:protocols}. 

\subsection{Vector Field vs. Transport Map}\label{sec:exp-vf-qm}

\begin{figure}[htbp]
    \centering
    \includegraphics[width=0.33\linewidth]{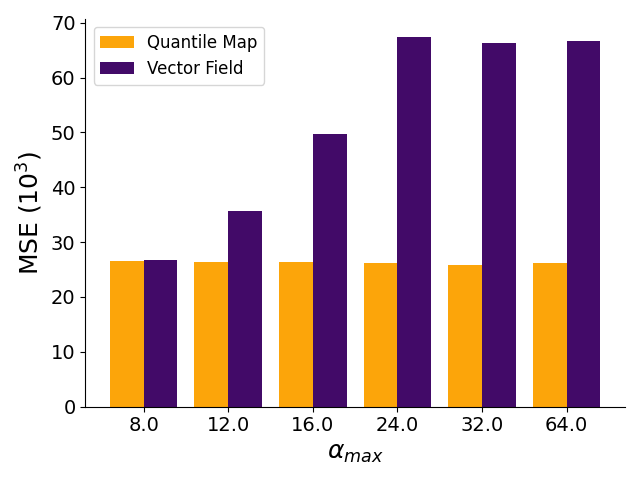}
    \caption{Promoter design: MSE of A\&M (quantile map) and DFM-VF (vector field) for increasing $\alpha_{\max}$, at NFE $= 100$ (lower is better).}
    \label{fig:qm_vs_vf}
\end{figure}

We compare A\&M, which uses the quantile map, with DFM-VF, which integrates the vector field, at fixed NFE, for increasing values of $\alpha_{\max}$ on DNA and of the scale $a$ on QM9 (\Figref{fig:qm_vs_vf} and Appendix~\ref{ap:exp-transport}). 
For small values, the two samplers perform equally: the Euler error of the vector field remains negligible, so that the quantile map is not intrinsically more accurate. 
As the schedule reaches higher concentrations, the vector field degrades and eventually collapses whereas the quantile map remains stable. 
This matters when the best schedule is concentrated: on promoter design, the quantile map performs best at $\alpha_{\max} = 32$, well beyond the point where the vector field degrades ($\alpha_{\max} \ge 12$), and on QM9, the vector field already degrades at the schedule we use ($a = 3$). 
Finally, the quantile map is $1.4$ to $1.7$ times faster (Table~\ref{tab:time}).

\subsection{Effect of $\eta$ and $\lambda$}\label{sec:exp-ablation}

Starting from C\&M ($\lambda = 0$, $\eta = 0$), we vary one parameter at a time, with the same trained denoiser (Appendix~\ref{ap:results}).

\begin{figure}[htbp]
    \centering
    \begin{subfigure}[b]{0.32\textwidth}
        \centering
        \includegraphics[width=\textwidth]{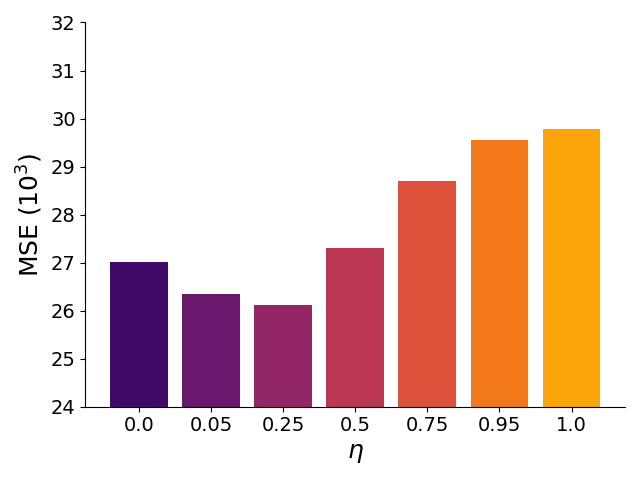}
        \caption{Promoter design (MSE)}
    \end{subfigure}
    \hfill
    \begin{subfigure}[b]{0.32\textwidth}
        \centering
        \includegraphics[width=\textwidth]{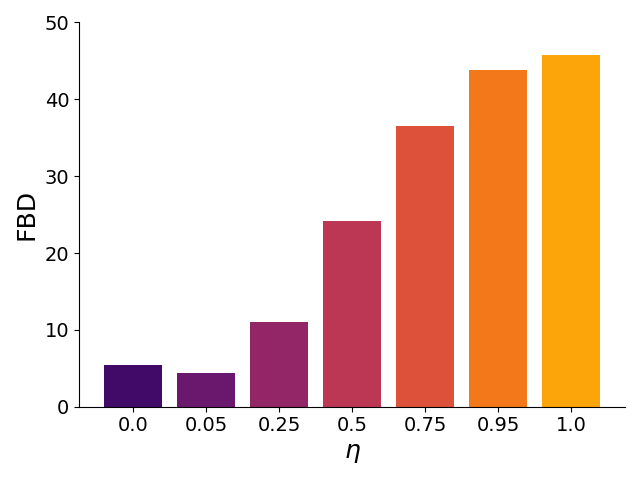}
        \caption{Melanoma (FBD)}
    \end{subfigure}
    \hfill
    \begin{subfigure}[b]{0.32\textwidth}
        \centering
        \includegraphics[width=\textwidth]{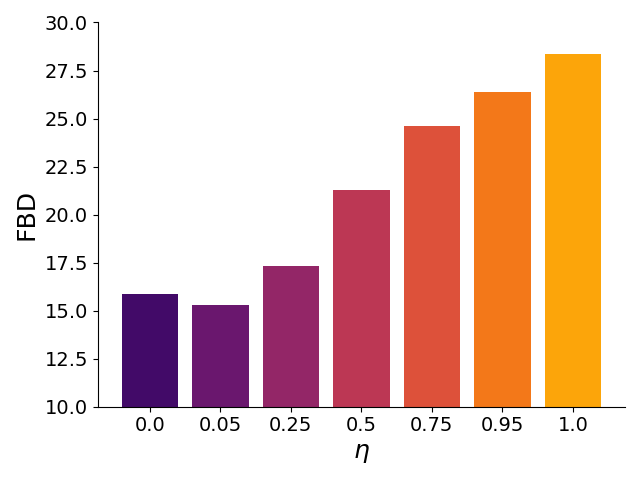}
        \caption{Fly Brain (FBD)}
    \end{subfigure}
    \caption{Effect of $\eta$ on DNA, from C\&M ($\eta = 0$) to C\&R ($\eta = 1$), with $\lambda = 0$ (lower is better). Standard deviations and results on molecular graphs are given in Appendix~\ref{ap:results}.}
    \label{fig:eta_plots}
\end{figure}

\paragraph{Parameter $\eta$.}
With $\eta = 0.05$, every distribution metric improves over C\&M ($\eta = 0$) on every dataset, and over C\&R ($\eta = 1$). The best results are obtained for $\eta \in \{0.05, 0.25\}$ (\Figref{fig:eta_plots}; Tables~\ref{tab:dna-eta}, \ref{tab:qm9-eta}, and~\ref{tab:zinc-eta}). Larger values of $\eta$ keep the invalid rate low but degrade the distribution metrics. This is consistent with the trade-off of Section~\ref{sec:corrector}: the corrector repairs off-path errors (Proposition~\ref{prop:contraction}), but erases dependencies between positions.

\begin{figure}[htbp]
    \centering
    \begin{subfigure}[b]{0.32\textwidth}
        \centering
        \includegraphics[width=\textwidth]{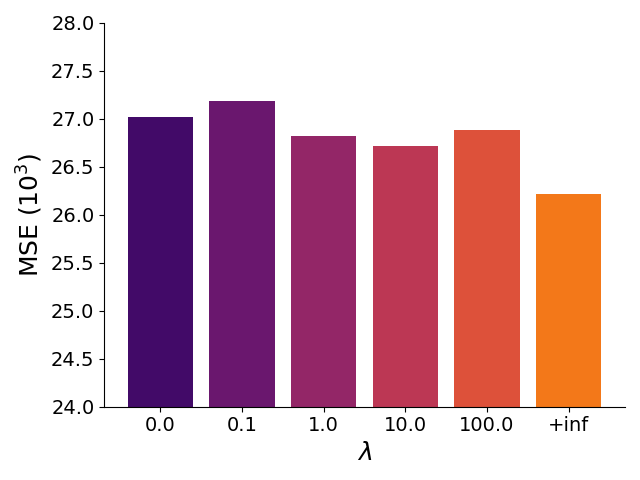}
        \caption{Promoter design (MSE)}
    \end{subfigure}
    \hfill
    \begin{subfigure}[b]{0.32\textwidth}
        \centering
        \includegraphics[width=\textwidth]{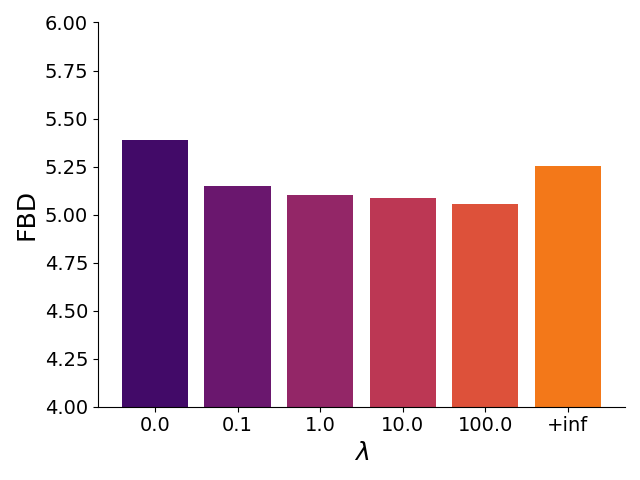}
        \caption{Melanoma (FBD)}
    \end{subfigure}
    \hfill
    \begin{subfigure}[b]{0.32\textwidth}
        \centering
        \includegraphics[width=\textwidth]{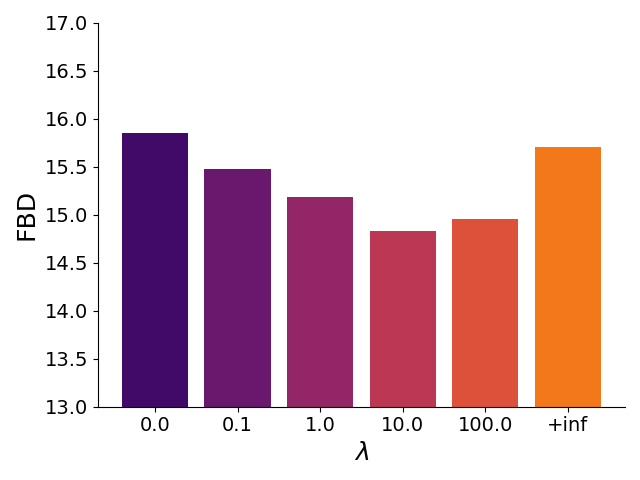}
        \caption{Fly Brain (FBD)}
    \end{subfigure}
    \caption{Effect of $\lambda$ on DNA, from C\&M ($\lambda = 0$) to A\&M ($\lambda = \infty$), with $\eta = 0$ (lower is better). Standard deviations and results on molecular graphs are given in Appendix~\ref{ap:results}.}
    \label{fig:lambda_plots}
\end{figure}

\paragraph{Parameter $\lambda$.}
Its effect is small, and the best value varies across datasets and metrics (\Figref{fig:lambda_plots}; Tables~\ref{tab:dna-lambda}, \ref{tab:qm9-lambda}, and~\ref{tab:zinc-lambda}), as expected from Section~\ref{sec:approximations}.

\subsection{Sampler Comparison}

Finally, we compare our GDFM with other Dirichlet-based samplers on all five benchmarks (Tables~\ref{tab:combined_evaluation}, \ref{tab:qm9_methods} and~\ref{tab:zinc_methods}).
GDFM achieves the best distributional metrics (MSE, FBD, FCD, NSPDK) in all five settings, sometimes on par with other configurations. UNSID attains the lowest invalid rate, but only by a small margin ($0.02\%$ vs.\ $0.05\%$ on QM9 and $0.12\%$ vs.\ $0.13\%$ on ZINC250k), and at the cost of much worse distributional metrics (e.g., an FCD of $0.569$ vs.\ $0.146$ on QM9). Compared with DFM-QM, GDFM also significantly reduces the invalid rate. Appendix~\ref{ap:results} reports comparisons with additional baselines.

\subsection{Sampler Comparison}\label{sec:exp-comparison}

Finally, we compare GDFM, i.e., C\&M with a light corrector, with the other Dirichlet samplers (Tables~\ref{tab:combined_evaluation}, \ref{tab:qm9_methods}, and~\ref{tab:zinc_methods}). GDFM achieves the best distribution metrics across all five settings, matching A\&M on promoter design and fly brain enhancers. C\&R attains the lowest invalid rate, but only by a small margin ($0.02\%$ vs.\ $0.05\%$ on QM9 and $0.12\%$ vs.\ $0.13\%$ on ZINC250K), and at the cost of much worse distribution metrics (e.g., an FCD of $0.569$ vs.\ $0.146$ on QM9). Compared with A\&M, GDFM also reduces the invalid rate substantially, from $0.32\%$ to $0.05\%$ on QM9 and from $3.79\%$ to $0.13\%$ on ZINC250K. Appendix~\ref{ap:baselines} reports comparisons with additional baselines.

\begin{table}[htbp]
    \centering
    \caption{DNA sequence generation (NFE $= 100$, mean $\pm$ std, lower is better). (a)~Promoter design: MSE between the predicted regulatory activities of generated and reference sequences. (b)~Unconditional enhancer generation: FBD on Melanoma (MEL.) and Fly Brain (F.B.). DFM-VF* uses $\alpha_{\max} = 8$, its best value, since it collapses at larger values; the other samplers use $\alpha_{\max} = 32$. On enhancers, all samplers use $\alpha_{\max} = 8$. GDFM uses $\lambda = 0$, with $\eta = 0.25$ on promoter design and $\eta = 0.05$ on enhancers.}
    \label{tab:combined_evaluation}
    \begin{sc}
    \begin{small}
        \begin{tabular}{lccc}
        \toprule
        Method & MSE ($\times 10^{-3}$) & MEL. FBD & F.B. FBD \\
        \midrule
        C\&R (UNSID) & $29.8 \pm 0.3$ & $45.7 \pm 0.5$ & $28.4 \pm 0.6$ \\
        DFM-VF       & $26.9 \pm 0.5$ & $\phantom{0}5.3 \pm 0.3$ & $15.7 \pm 0.4$ \\ 
        A\&M (ours)  & $25.9 \pm 0.7$ & $\phantom{0}5.3 \pm 0.2$ & $15.7 \pm 0.4$ \\
        GDFM (ours)  & $\mathbf{26.1} \pm 0.3$ & $\phantom{0}\mathbf{4.4} \pm 0.5$ & $\mathbf{15.3} \pm 0.8$ \\
        \bottomrule
        \end{tabular}
        \caption{Unconditional enhancer generation}
        \label{tab:enhancer-design}
    \end{small}
    \end{sc}
\end{table}

\begin{table}[t]
    \centering
    \caption{Molecular graph generation on QM9 ($a = 3$, NFE $= 128$, lower is better). GDFM uses $\lambda = 0$ and $\eta = 0.05$.}
    \label{tab:qm9_methods}
    \small\scshape
    \begin{tabular}{lcccc}
        \toprule
        Method & FCD & NSPDK ($\times 10^{-3}$) & PGD & Invalid (\%) \\
        \midrule
        C\&R (UNSID) & 0.569 & 1.251 & 0.148 & \textbf{0.02} \\
        DFM-VF       & 0.170 & 0.354 & --    & 5.22 \\ 
        A\&M (ours)  & 0.170 & 0.321 & 0.114 & 0.32 \\
        GDFM (ours)  & \textbf{0.146} & \textbf{0.279} & \textbf{0.080} & 0.05 \\
        \bottomrule
    \end{tabular}
\end{table}

\begin{table}[t]
    \centering
    \caption{Molecular graph generation on ZINC250K ($a = 6$, NFE $= 128$, lower is better). GDFM uses $\lambda = 0$ and $\eta = 0.25$. DFM-VF collapses at this schedule (Appendix~\ref{ap:dfm-instability}).}
    \label{tab:zinc_methods}
    \small\scshape
    \begin{tabular}{lcccc}
        \toprule
        Method & FCD & NSPDK ($\times 10^{-3}$) & PGD & Invalid (\%) \\
        \midrule
        C\&R (UNSID) & 3.325  & 2.830   & 0.857 & \textbf{0.12} \\
        DFM-VF       & 38.221 & 291.810 & --    & 3.33 \\ 
        A\&M (ours)  & 4.268  & 3.802   & 0.878 & 3.79 \\
        GDFM (ours)  & \textbf{2.414} & \textbf{1.497} & \textbf{0.836} & 0.13 \\
        \bottomrule
    \end{tabular}
\end{table}

\section{Conclusion}

We revisited the Dirichlet Flow Matching sampler in two ways. First, we removed the vector-field integration and replaced it by the exact conditional transport: the Beta quantile map. Replacing the averaging under the posterior by sampling yields an exact sampler per position for any step size. This sampler is at the corner of a two-parameter family of samplers which generalize flow matching. A first axis interpolates between sampling and averaging. A second axis interpolates between the deterministic conditional transport map and independent resampling, acting as a corrector sampler. We show that a small amount of noise ($\eta = 0.05$) yields consistently improved results over both standard DFM and UNSID.

\newpage
\bibliography{main}
\bibliographystyle{iclr2027_conference}

\newpage
\appendix
\section{Appendix}
\section{Background on Flow Matching}\label{sec:fm_background}

Flow matching \citep{lipman2022flow, liu2022flow} learns a velocity field that transports samples from a tractable noise distribution $\vx_0 \sim q_0$ onto the data distribution $\vx_1 \sim \pdata$. A time-dependent vector field $u_t$ \emph{generates} a probability path $(q_t)_{t \in [0,1]}$ if the flow of the ODE $\mathrm{d}\vx_t/\mathrm{d}t = u_t(\vx_t)$ transports $q_0$ onto $q_t$ for every $t$. Under mild conditions, this is equivalent to the continuity equation
\begin{equation}\label{eq:continuity}
  \partial_t q_t(\vx) + \nabla \cdot \bigl(q_t(\vx)\, u_t(\vx)\bigr) = 0.
\end{equation}

The construction proceeds by first defining a \emph{conditional probability path} $q_t(\vx \mid \vx_1)$, with boundary conditions $q_0(\vx \mid \vx_1) = q_0(\vx)$ and $q_1(\vx \mid \vx_1) \approx \delta(\vx - \vx_1)$, together with a \emph{conditional vector field} $u_t(\vx \mid \vx_1)$ that generates it. Marginalizing over the data yields the \emph{marginal probability path}
\begin{equation}\label{eq:marginal-path}
  q_t(\vx) = \int q_t(\vx \mid \vx_1)\, \pdata(\vx_1)\, \mathrm{d}\vx_1,
\end{equation}
which bridges noise and data, and which is generated by the \emph{marginal vector field}
\begin{equation}\label{eq:marginal-vector-field}
  v_t(\vx) = \int u_t(\vx \mid \vx_1)\, \frac{q_t(\vx \mid \vx_1)\, \pdata(\vx_1)}{q_t(\vx)}\, \mathrm{d}\vx_1
  = \mathbb{E}\bigl[u_t(\vx \mid \vx_1) \bigm| \vx_t = \vx\bigr],
\end{equation}
the expectation being over the posterior of the endpoint given $\vx_t = \vx$. That $v_t$ generates $q_t$ follows from the linearity of \Eqref{eq:continuity} in $(q_t, q_t u_t)$: averaging the equations satisfied by the conditional pairs over $\pdata$ yields the equation for $(q_t, v_t)$, since $\int q_t(\vx \mid \vx_1)\, u_t(\vx \mid \vx_1)\, \pdata(\vx_1)\, \mathrm{d}\vx_1 = q_t(\vx)\, v_t(\vx)$.

\paragraph{Flow maps and transport maps.}
The conditional path is often specified through a \emph{conditional flow map} $\phi_t(\cdot \mid \vx_1)$, which pushes $\vx_0 \sim q_0$ onto $\vx_t = \phi_t(\vx_0 \mid \vx_1) \sim q_t(\cdot \mid \vx_1)$. The vector field that generates the path then follows by differentiation along trajectories,
\begin{equation}\label{eq:flow-map-vector-field}
  u_t\bigl(\phi_t(\vx_0 \mid \vx_1) \bigm| \vx_1\bigr) = \frac{\mathrm{d}}{\mathrm{d}t}\, \phi_t(\vx_0 \mid \vx_1),
\end{equation}
and the map $\psi^t_s := \phi_s \circ \phi_t^{-1}$ transports $q_t(\cdot \mid \vx_1)$ onto $q_s(\cdot \mid \vx_1)$ in a single step. The flow map is generally taken to be the shortest path joining the two endpoints: a straight line in Euclidean space \citep{liu2022flow, lipman2022flow}, $\phi_t(\vx_0 \mid \vx_1) = t\,\vx_1 + (1-t)\,\vx_0$, for which $u_t(\vx \mid \vx_1) = (\vx_1 - \vx)/(1-t)$, or a geodesic on Riemannian manifolds \citep{chen2023riemannian}. On the simplex, however, the straight line yields pathological conditional paths (Appendix~\ref{ap:dfm}). DFM therefore specifies the conditional path directly, as a Dirichlet distribution, and derives a conditional vector field that generates it. Section~\ref{sec:exact-flow} instead constructs the transport map $\psi^t_s$ of this path in closed form.

\section{Related Dirichlet Samplers}\label{ap:related_work_detailed}

This section details the three methods that define a Dirichlet probability path, namely DFM, UNSID, and SDM, and relates them to our framework. Apart from these comparisons, we claim no contribution here. All three methods factorize the path across positions (\Eqref{eq:factorized-path}), so that we describe them for a single position, with endpoint $\rvx_1 = \ve_i$.

\subsection{Dirichlet Flow Matching}\label{ap:dfm}

\paragraph{Pathologies of the linear interpolant.}
The most direct way to apply flow matching on the simplex is to use the straight-line flow map of Appendix~\ref{sec:fm_background}, $\vx_t = t\,\ve_i + (1-t)\,\vx_0$, with uniform noise $\vx_0 \sim \Dir(\vone_K)$. \citet{DirichletFlowMating} showed that this \emph{linear flow matching} yields pathological conditional paths. Since $\vx_t$ is an affine contraction of $\vx_0$ toward $\ve_i$, the conditional path $q_t(\cdot \mid \ve_i)$ is the uniform distribution on the sub-simplex $\{\vx \in \sS_K : x_i \ge t\}$, with density $(K-1)!\,(1-t)^{-(K-1)}$ on it and zero outside. Its support therefore shrinks over time, and its density is discontinuous at the boundary $x_i = t$. Because all conditional densities take the same value on their supports, the posterior has the simple form
\begin{equation}\label{eq:linear-posterior}
  P_t(\ve_i \mid \vx) = \frac{\pdata(\ve_i)\, \mathbb{I}[x_i \ge t]}{\sum_{j=1}^{K} \pdata(\ve_j)\, \mathbb{I}[x_j \ge t]},
\end{equation}
that is, the data prior restricted to the vertices whose coordinate is at least $t$. Three consequences follow.
\begin{itemize}
  \item \emph{Early commitment.} Since the coordinates of $\vx$ sum to one, at most $\lfloor 1/t \rfloor$ of them are at least $t$. Hence, for $t > 1/k$, the posterior is supported on at most $k-1$ vertices \citep[Proposition~1]{DirichletFlowMating}: the model must rule out a candidate vertex at each of the times $1/K, 1/(K-1), \dots, 1/2$ at the latest, and for $t > 1/2$ the posterior is one-hot on $\arg\max_j x_j$. All decisions are thus taken during the first half of the trajectory, in a window that becomes more crowded as $K$ grows.
  \item \emph{Discontinuous training target.} The posterior of \Eqref{eq:linear-posterior} is piecewise constant and jumps across the hyperplanes $x_j = t$, and so does the marginal vector field $v_t(\vx) = \sum_{i} P_t(\ve_i \mid \vx)\,(\ve_i - \vx)/(1-t)$ that the network must approximate.
  \item \emph{Sensitivity to the step size.} Since the marginal field changes direction abruptly, large integration steps cross these discontinuities, which makes sampling sensitive to the step size, especially for large $K$ \citep{DirichletFlowMating}.
\end{itemize}
These pathologies stem from the straight-line flow map, which does not control the conditional path and makes its support contract. DFM therefore defines the conditional path directly, with full support at all times, and derives a vector field that generates it.

\paragraph{Dirichlet probability paths.}
DFM defines the conditional path as a Dirichlet distribution that concentrates on the target vertex,
\begin{equation}\label{eq:probability-path}
  q_t(\vx \mid \ve_i) = \Dir\bigl(\vx;\ \vone_K + \alpha_t\, \ve_i\bigr),
\end{equation}
with a schedule $\alpha_t$ increasing from $\alpha_0 = 0$. At $\alpha_t = 0$, the path is the uniform distribution on $\sS_K$; as $\alpha_t \to \infty$, it concentrates on $\ve_i$, thus meeting the boundary conditions of Appendix~\ref{sec:fm_background}; and it keeps full support on $\sS_K$ at all times. \citet{DirichletFlowMating} parametrize time directly by the concentration, $\alpha_t = t \in [0,\infty)$, and stop at a finite concentration, $\alpha_{\max} = 8$ in our notation (Section~\ref{sec:ddm}).

\paragraph{Conditional vector field.}
Assuming that the conditional flow moves each point toward the target vertex, \citet{DirichletFlowMating} use the ansatz $u(\vx \mid \ve_i) = C(x_i, \alpha)\,(\ve_i - \vx)$ and derive, in the parametrization $\alpha_t = t$,
\begin{equation}\label{eq:vectorfield}
  C(x_i, \alpha) = -\tilde I_{x_i}(\alpha+1,\, K-1)\, \frac{\mathcal{B}(\alpha+1,\, K-1)}{(1-x_i)^{K-1}\, x_i^{\alpha}},
\end{equation}
where $\tilde I_x(a, b) = \partial_a I_x(a, b)$ is the derivative of the regularized incomplete Beta function with respect to its first parameter, and $\mathcal{B}$ is the Beta function. For a general schedule, the chain rule gives $u_t(\vx \mid \ve_i) = \dot\alpha_t\, C(x_i, \alpha_t)\,(\ve_i - \vx)$, i.e., $C_t(y) = \dot\alpha_t\, C(y, \alpha_t)$ in the notation of Section~\ref{sec:ddm}. Equivalently, writing $F_\alpha$ and $f_\alpha$ for the CDF and the density of $\mathrm{Beta}(1+\alpha, K-1)$, the law of the target coordinate,
\begin{equation}\label{eq:C-general}
  C(y, \alpha) = -\frac{\partial_\alpha F_\alpha(y)}{(1-y)\, f_\alpha(y)},
\end{equation}
which is the form used in Appendix~\ref{ap:proofs}.

\paragraph{Marginal vector field and sampling.}
Since the endpoint is a vertex, the marginal vector field of \Eqref{eq:marginal-vector-field} is a finite mixture of conditional fields, weighted by the posterior over the clean category,
\begin{equation}\label{eq:marginal-vectorfield-dfm}
  v_t(\vx) = \sum_{i=1}^{K} P_t(\ve_i \mid \vx)\, u_t(\vx \mid \ve_i)
  = \mathbb{E}_{\rvx_1 \sim P_t(\cdot \mid \vx)}\bigl[u_t(\vx \mid \rvx_1)\bigr].
\end{equation}
The true posterior is unavailable. DFM replaces it by a denoiser $P^\theta_t(\rvx_1^\ell = \ve_i \mid \rvx_t)$ that outputs, for each position, logits over the $K$ categories conditioned on the whole noisy sequence, and that is trained with a cross-entropy objective, which shares its minimizer with the flow matching loss. At inference, DFM draws $\rvx_0 \sim q_0$, i.e., uniform noise on each simplex, and integrates the marginal field position-wise with an Euler scheme,
\begin{equation}\label{eq:dfm_sampler}
  \rvx_{t+h} = \rvx_t + h\, v_t(\rvx_t).
\end{equation}

\subsection{Numerical Issues of the Vector Field}\label{ap:vf-numerics}

Sampling with the vector field of \Eqref{eq:vectorfield} raises three numerical issues, which we evaluate empirically in Appendix~\ref{ap:dfm-instability}.

\emph{Leaving the simplex.} An Euler step of size $\Delta\alpha$ along $u(\cdot \mid \ve_i)$ maps $\vx$ to $(1 - \Delta\alpha\, C)\,\vx + \Delta\alpha\, C\, \ve_i$, which stays on the simplex if and only if $\Delta\alpha\, C(x_i, \alpha) \le 1$. Since $C(\cdot, \alpha) \le \bigl(\psi_0(\alpha+K) - \psi_0(\alpha+1)\bigr)/(K-1) \le 1/(\alpha+1)$, where $\psi_0$ is the digamma function, this holds whenever $\Delta\alpha \le \alpha + 1$. The first bound is tight, attained as $x_i \to 1$, so that the step can only leave the simplex on very coarse grids, e.g., for $K = 4$, with a first step $\Delta\alpha > 1.6$.

\emph{Underflow.} When $\alpha$ is large and $x_i$ is small, both $\tilde I_{x_i}$ in the numerator and $x_i^{\alpha}$ in the denominator of \Eqref{eq:vectorfield} underflow in single precision. Their ratio is moderate, but it cannot be computed: once $x_i^{\alpha}$ becomes subnormal, $C$ overflows to infinity and the vector field becomes NaN, which propagates through the network to all subsequent steps. A log-space implementation would mitigate this issue; the quantile map avoids it altogether, since it never forms this ratio.

\emph{Finite differences.} The reference implementation of DFM approximates $\partial_\alpha I_x(\alpha+1, K-1)$ by finite differences in $\alpha$ on a precomputed grid in $x$, with linear interpolation. Since $I_x(a, b) = x^a\, G(x, a)$ with $G$ smooth, $\partial_a I_x(a, b) = x^a\bigl(G(x,a)\ln x + \partial_a G(x,a)\bigr)$, which linear interpolation cannot resolve below the first grid node: for $x_i < \delta$, with $\delta$ the grid spacing, the relative error is of order $(\delta/x_i)^{\alpha}$.

\subsection{Unrestrained Simplex Denoising}\label{ap:unsid}

\citet{unsid} introduced two ideas that we use in this paper: the UNSID sampler, which we call C\&R, and the Voronoi probability. The core idea of UNSID is a non-Markovian noising process, in which noisy states at different times are conditionally independent given the clean data point. Instead of following an ODE trajectory, the sampler then repeatedly draws a clean data point from the posterior and renoises it.

\subsubsection{Sampler}\label{ap:unsid_method}

\paragraph{Probability path.}
In principle, UNSID accommodates any probability path $(q_t)_{t \in [0,1)}$ on the simplex. In practice, it uses the Dirichlet path of DFM,
\begin{equation}\label{eq:unsid-path}
  q_t(\rvx_t \mid \ve_i) = \Dir\bigl(\rvx_t;\ \vone_K + \alpha_t \ve_i\bigr),
  \qquad \alpha_t = -a \log(1-t),
\end{equation}
with $a > 0$, so that $\alpha_0 = 0$ and $\alpha_t \to \infty$ as $t \to 1$. It also proposes to replace the uniform prior by a mixture of Dirichlet distributions weighted by the empirical category marginals.

\paragraph{Conditional independence.}
The denoiser is trained by cross-entropy on pairs $(\rvx_1, \rvx_t)$ with $\rvx_t \sim q_t(\cdot \mid \rvx_1)$. Training thus only involves the marginals of the noising process at each time, and the coupling between noisy states at different times is a free design choice. UNSID makes them conditionally independent given the clean data point:
\begin{equation}\label{eq:conditional_indep}
  q_t(\rvx_t \mid \rvx_s, \rvx_1) = q_t(\rvx_t \mid \rvx_1), \qquad s \neq t.
\end{equation}
This freedom in the coupling is what our design space exploits: any conditional transition that preserves the conditional path can be used with the same trained denoiser.

\paragraph{Sampling.}
Under \Eqref{eq:conditional_indep}, the conditional transition is $p_{t+h}(\rvx_{t+h} \mid \rvx_t, \rvx_1) = q_{t+h}(\rvx_{t+h} \mid \rvx_1)$. Mixing it under the posterior, as in \Eqref{eq:mixture-kernel}, gives
\begin{equation}\label{eq:denoising}
\begin{aligned}
  p_{t+h}(\rvx^\ell_{t+h} \mid \rvx_t)
  &= \sum_{i=1}^{K} P_t(\rvx_1^\ell = \ve_i \mid \rvx_t)\, q_{t+h}(\rvx^\ell_{t+h} \mid \ve_i) \\
  &= \mathbb{E}_{\rvx^\ell_1 \sim P_t(\cdot \mid \rvx_t)}\bigl[q_{t+h}(\rvx^\ell_{t+h} \mid \rvx^\ell_1)\bigr].
\end{aligned}
\end{equation}
Each step thus draws an endpoint from the posterior and renoises it independently of $\rvx_t$; in practice, the true posterior is replaced by the denoiser. Since $q_{t+h}(\cdot \mid \rvx_1)$ is the conditional path itself, the kernel trivially satisfies \Eqref{eq:marginal-preservation}: like C\&M, C\&R is marginal-preserving for any step size, and subject to the same factorization error across positions.

\paragraph{Relation to our framework.}
C\&R is the corner $(\lambda = 0,\ \eta = 1)$ of the design space of Section~\ref{sec:generalized-kernels}. With $\lambda = 0$, an endpoint $\ve_i$ is drawn from the posterior rather than averaged over. With $\eta = 1$, the corrector $\gT^{t+h}_1$ discards its input and returns a fresh sample of $q_{t+h}(\cdot \mid \ve_i)$, so that $\gK_1(\cdot \mid \rvx_t, \ve_i) = q_{t+h}(\cdot \mid \ve_i)$ whatever the predictor, which is exactly the kernel of \Eqref{eq:denoising}. Decreasing $\eta$ from $1$ to $0$ keeps the committed endpoint but retains a growing fraction of the transported state $\psi^t_{t+h}(\rvx_t \mid \ve_i)$, down to C\&M at $\eta = 0$.

\subsubsection{Voronoi Probability}\label{ap:voronoi}

Let $\sV_k = \{\vx \in \sS_K : \|\vx - \ve_k\| \le \|\vx - \ve_j\|\ \forall j \neq k\}$ denote the Voronoi region of vertex $k$, i.e., the set of points whose nearest vertex is $\ve_k$. We have $\vx \in \sV_k \iff x_k = \max_j x_j$. The \emph{Voronoi probability} at time $t$ is the probability that the noisy state lies in the Voronoi region of its endpoint,
\begin{equation}\label{eq:voronoi}
  V_t = \mathbb{P}\bigl(\rvx_t \in \sV_i \bigm| \rvx_1 = \ve_i\bigr) = \int_{\sV_i} q_t(\vx \mid \ve_i)\, \mathrm{d}\vx,
\end{equation}
which, for the symmetric paths considered here, does not depend on $i$. It is the probability of recovering the clean category by taking $\arg\max_j x_{t,j}$, and it increases from $1/K$ at $t = 0$ to $1$ as $t \to 1$. For the Dirichlet path of \Eqref{eq:unsid-path}, it has the closed form
\begin{equation}\label{eq:voronoi-closed}
  V_t = \sum_{k=0}^{K-1} (-1)^k \binom{K-1}{k}\, (k+1)^{-(1+\alpha_t)}.
\end{equation}
Indeed, writing $\rvx_t = \vg / \sum_j g_j$ with independent $g_i \sim \Gamma(1+\alpha_t)$ and $g_j \sim \Gamma(1)$ for $j \neq i$, we have $V_t = \mathbb{P}(g_j \le g_i\ \forall j \ne i) = \mathbb{E}\bigl[(1 - e^{-g_i})^{K-1}\bigr]$, and expanding the power with $\mathbb{E}[e^{-k g_i}] = (1+k)^{-(1+\alpha_t)}$ gives \Eqref{eq:voronoi-closed}. The Voronoi probability is a convenient tool to calibrate the probability path: it measures how much the noisy state reveals about its endpoint over time, and \citet{unsid} use it to choose the schedule parameter $a$.

\subsection{Simplex Diffusion Models}\label{ap:SDM}

\citet{SDM} consider the generalized Dirichlet path of \Eqref{eq:sdm-path}, with concentration $\va_t = c_t\bigl(\gamma_t\, \ve_i + (1-\gamma_t)\, \bm{\pi}\bigr)$, where $c_t = \sum_j a_{t,j}$ is the total concentration, $\gamma_t$ the weight of the target vertex, and $\bm{\pi}$ a base distribution with positive entries. Like UNSID, SDM commits to an endpoint drawn from the posterior at each step. It differs in the conditional transition, which avoids numerical integration while retaining part of $\rvx_t$ through a churn parameter $\kappa \in [0,1]$.

\paragraph{Conditional transition.}
Given $\rvx_t$ and the committed endpoint $\ve_i$, an SDM step from $t$ to $t+h$ draws
\begin{align}
  \tilde{x}_{j} &= \frac{B_j\, x_{t,j}}{\sum_{k=1}^K B_k\, x_{t,k}},
  &B_j &\sim \mathrm{Beta}\bigl((1-\kappa)\, a_{t,j},\ \kappa\, a_{t,j}\bigr), \label{eq:sdm-thinning}\\
  \rvx_{t+h} &= W\, \tilde{\rvx} + (1-W)\, \rvv,
  &W &\sim \mathrm{Beta}\bigl((1-\kappa)\, c_t,\ c_{t+h} - (1-\kappa)\, c_t\bigr), \label{eq:sdm-step}\\
  & &\rvv &\sim \Dir\bigl(\va_{t+h} - (1-\kappa)\,\va_t\bigr), \notag
\end{align}
with all variables independent, which requires $\va_{t+h} \ge (1-\kappa)\,\va_t$ componentwise. This holds for every $\kappa$ when both parts of $\va_t$ are non-decreasing in $t$, e.g., when the concentration $c_t(1-\gamma_t)$ placed on $\bm{\pi}$ is constant, as in \Eqref{eq:general-path}. In the Gamma representation of the Dirichlet distribution, the thinning step of \Eqref{eq:sdm-thinning} keeps a Beta-thinned fraction $1-\kappa$ of the Gamma mass of each coordinate, so that $\tilde{\rvx} \sim \Dir\bigl((1-\kappa)\,\va_t\bigr)$ when $\rvx_t \sim \Dir(\va_t)$. The innovation $\rvv$ carries the increment $\va_{t+h} - \va_t$ of the path together with the fraction $\kappa$ of $\va_t$ that thinning removed, and the two parameters of $W$ are the total masses of the kept part and of the innovation. By Gamma additivity, $\rvx_{t+h} \sim \Dir(\va_{t+h})$: the transition preserves the conditional path for every $\kappa$ and every step size.

\paragraph{Special cases.}
For $\kappa = 1$, the thinned state carries no mass, $W = 0$, and $\rvx_{t+h} = \rvv \sim \Dir(\va_{t+h})$ is drawn independently of $\rvx_t$: SDM reduces to C\&R. For $\kappa = 0$, thinning is the identity, $\tilde{\rvx} = \rvx_t$, and $\rvx_{t+h} = W \rvx_t + (1-W)\,\rvv$ with $W \sim \mathrm{Beta}(c_t,\ c_{t+h} - c_t)$ and $\rvv \sim \Dir(\va_{t+h} - \va_t)$. When the concentration on $\bm{\pi}$ is constant, $c_t(1-\gamma_t) = c$, as for DFM's path ($c = K$), the increment $\va_{t+h} - \va_t = (c_{t+h} - c_t)\,\ve_i$ is carried by the target vertex alone, so that $\rvv = \ve_i$ and
\begin{equation}\label{eq:sdm-kappa0}
  \rvx_{t+h} = W\, \rvx_t + (1-W)\, \ve_i,
  \qquad
  W \sim \mathrm{Beta}(c_t,\ c_{t+h} - c_t),
  \qquad
  \mathbb{E}[W] = \frac{c_t}{c_{t+h}} = \frac{1-\gamma_{t+h}}{1-\gamma_t}.
\end{equation}
The state thus moves to a \emph{random} point on the segment between $\rvx_t$ and $\ve_i$. On average, this move follows the conditional flow map of the linear interpolant, $\rvx_t \mapsto \frac{1-\gamma_{t+h}}{1-\gamma_t}\rvx_t + \frac{\gamma_{t+h}-\gamma_t}{1-\gamma_t}\ve_i$, whatever the concentration. This randomness does not vanish as $h \to 0$: in the Gamma representation, the mass of the target coordinate grows by independent Gamma increments, i.e., follows a Gamma process, so that the continuous-time limit is a pure-jump process rather than an ODE. The transition becomes deterministic only as $c \to \infty$, where $W \to c_t/c_{t+h}$ and the step reduces to the linear interpolant flow map. In that limit, however, the path itself collapses onto the deterministic curve $\gamma_t \ve_i + (1-\gamma_t)\bm{\pi}$, and the transition is the linear interpolant that DFM was designed to avoid (Appendix~\ref{ap:dfm}).

\paragraph{Differences with our framework.}
SDM and the corrector axis of Section~\ref{sec:corrector} share their ingredients: the same Dirichlet path, the same Beta--Gamma thinning identity, marginal preservation for every value of the churn parameter and every step size, and the same endpoint, C\&R, at $\kappa = \eta = 1$. They combine these ingredients differently, which leads to different families of samplers.
\begin{itemize}
  \item \emph{Decomposition of the step.} Our kernel $\gK_\eta = \gT^{t+h}_\eta \circ \psi^t_{t+h}$ separates a deterministic \emph{predictor}, the transport map that moves $q_t(\cdot\mid\ve_i)$ onto $q_{t+h}(\cdot\mid\ve_i)$, from a \emph{corrector} that leaves $q_{t+h}(\cdot\mid\ve_i)$ invariant. SDM has no deterministic predictor: it applies the thinning at time $t$, directly to $\rvx_t$, and adds the increment of the path to the refreshed mass in a single random innovation. Its churn parameter $\kappa$ plays the role of our $\eta$, the refreshed fraction, but the two kernels define different couplings between $\rvx_t$ and $\rvx_{t+h}$.
  \item \emph{Deterministic end of the family.} At $\eta = 0$, our kernel is C\&M's Beta quantile map, i.e., the exact flow of DFM's conditional ODE for any step size (Proposition~\ref{prop:exact-flow}). At $\kappa = 0$, SDM moves to a random point on the segment toward $\ve_i$, whose mean follows the linear interpolant, and its continuous-time limit is a jump process. The SDM family therefore contains neither DFM's ODE nor its exact flow map, and it reaches a deterministic transition only in a degenerate limit, where it coincides with the linear interpolant.
  \item \emph{Role of the stochasticity.} In our decomposition, the predictor carries any discrepancy between the sampler's law and the path law forward unchanged, and the corrector contracts it (Proposition~\ref{prop:contraction}). The churn parameter thus has a single, interpretable role: it sets how strongly each step corrects errors, without affecting the deterministic transport. In SDM, transport and refresh are entangled in a single random move whose law depends on $\kappa$.
\end{itemize}

\section{Proofs}\label{ap:proofs}

\subsection{Proof of Proposition~\ref{prop:exact-flow} (Exact Conditional Transport)}\label{ap:proof-exact-flow}

\noindent\textbf{Proposition~\ref{prop:exact-flow}.}
\emph{The conditional transport map $\psi^t_{t+h}$ defined by \Eqref{eq:flow-map-def} pushes $q_t(\cdot \mid \ve_i)$ onto $q_{t+h}(\cdot \mid \ve_i)$ for any step size $h$, and thus generates the conditional path of \Eqref{eq:general-path}. Moreover, it is the flow map of DFM's conditional vector field $u_t(\cdot \mid \ve_i)$, extended to the generalized path.}

\begin{proof}
Fix a target vertex $\ve_i$ and write $q_t = q_t(\cdot \mid \ve_i) = \Dir(\va_t)$, with $\va_t = \alpha_t \ve_i + c\,\bm{\pi}$. As in Section~\ref{sec:exact-flow}, $F_t$ and $f_t$ denote the CDF and the density of $\mathrm{Beta}\bigl(\alpha_t + c\pi_i,\ c(1-\pi_i)\bigr)$; they are smooth in $(t, y)$, and $F_t$ is a strictly increasing bijection of $(0,1)$. For $\vx$ in the interior of $\sS_K$, we write
\begin{equation}\label{eq:polar}
  \vx = \bigl(x_i,\ (1-x_i)\,\vw\bigr), \qquad \vw := \frac{\vx_{-i}}{1-x_i} \in \sS_{K-1},
\end{equation}
where $\vw$ is the position of $\vx$ on the face opposite to $\ve_i$. This decomposition is a bijection, and \Eqref{eq:flow-map-def} reads $\psi^t_s(x_i, \vw) = \bigl(G^t_s(x_i), \vw\bigr)$: the map applies the quantile map to the target coordinate and leaves $\vw$ unchanged.

\emph{Push-forward.} In the Gamma representation, $\vx \sim \Dir(\va_t)$ is obtained by normalizing independent variables $y_j \sim \Gamma(a_{t,j})$. Then $x_i = y_i / (y_i + S)$, with $S = \sum_{j \ne i} y_j$, and $\vw = \vy_{-i}/S$. Since $y_i$, $S$, and $\vw$ are mutually independent, $x_i \sim \mathrm{Beta}\bigl(\alpha_t + c\pi_i,\ c(1-\pi_i)\bigr)$ and $\vw \sim \Dir(c\,\bm{\pi}_{-i})$ are independent. Conversely, since \Eqref{eq:polar} is a bijection, any $\vx$ whose coordinates $(x_i, \vw)$ have these independent laws is $\Dir(\va_t)$-distributed. Let now $\vx \sim q_t$. Since $F_t$ is continuous, $F_t(x_i)$ is uniform on $(0,1)$, so that $G^t_s(x_i) = F_s^{-1}\bigl(F_t(x_i)\bigr) \sim \mathrm{Beta}\bigl(\alpha_s + c\pi_i,\ c(1-\pi_i)\bigr)$, which remains independent of $\vw$, whose law does not depend on time. Hence $\psi^t_s(\vx \mid \ve_i) \sim \Dir(\va_s) = q_s$ for any $s \ge t$. In particular, $\psi^0_t$ pushes $q_0$ onto $q_t$ for every $t$, i.e., the transport map generates the conditional path.

\emph{Flow of the vector field.} For the path of \Eqref{eq:general-path}, we extend DFM's conditional vector field as
\begin{equation}\label{eq:general-vf}
  u_t(\vx \mid \ve_i) = C_t(x_i)\,(\ve_i - \vx),
  \qquad
  C_t(y) = -\frac{\partial_t F_t(y)}{(1-y)\, f_t(y)}.
\end{equation}
For DFM's path ($c = K$, $\bm{\pi} = \vone_K/K$), $\partial_t F_t = \dot\alpha_t\, \partial_\alpha F_\alpha$, so that $C_t(y) = \dot\alpha_t\, C(y, \alpha_t)$, with $C$ given by \Eqref{eq:C-general}, i.e., by \Eqref{eq:vectorfield}: \Eqref{eq:general-vf} is then exactly DFM's conditional vector field. Fix $t$ and $\vx$ in the interior of $\sS_K$, and let $\vx(s) := \psi^t_s(\vx \mid \ve_i)$ for $s \ge t$. By construction, $F_s\bigl(x_i(s)\bigr) = F_t(x_i)$ does not depend on $s$, and differentiating gives
\begin{equation*}
  \partial_s F_s\bigl(x_i(s)\bigr) + f_s\bigl(x_i(s)\bigr)\, \dot x_i(s) = 0,
  \qquad\text{i.e.,}\qquad
  \dot x_i(s) = C_s\bigl(x_i(s)\bigr)\,\bigl(1 - x_i(s)\bigr).
\end{equation*}
For $j \ne i$, $x_j(s) = \bigl(1 - x_i(s)\bigr)\, w_j$ with $\vw$ fixed, so that $\dot x_j(s) = -\dot x_i(s)\, w_j = -C_s\bigl(x_i(s)\bigr)\, x_j(s)$. These are the coordinates of $\dot\vx(s) = u_s\bigl(\vx(s) \mid \ve_i\bigr)$, with $\vx(t) = \vx$. Since $u_s$ is locally Lipschitz in the interior of $\sS_K$, this ODE has a unique solution, so that $\psi^t_s(\cdot \mid \ve_i)$ is its flow map from time $t$ to $s$. In particular, $\psi^t_{t+h}(\vx \mid \ve_i) = \vx + h\, u_t(\vx \mid \ve_i) + O(h^2)$, which is \Eqref{eq:cond-taylor}.
\end{proof}

\subsection{Proof of Proposition~\ref{prop:contraction} (Error Contraction)}\label{ap:contraction}

\noindent\textbf{Proposition~\ref{prop:contraction} (Error contraction).}
\emph{Fix the endpoint $\ve_i$ of a position. Whatever the law $\mu_t$ of $\rvx_t$, one step of \Eqref{eq:pc-kernel} returns a law $\mu_{t+h}$ that is no farther from the conditional path, in total variation:
\begin{equation*}
    \|\mu_{t+h} - q_{t+h}(\cdot\mid\ve_i)\|_{\mathrm{TV}} \;\le\; (1 - \varepsilon_\eta)\, \|\mu_t - q_t(\cdot\mid\ve_i)\|_{\mathrm{TV}},
\end{equation*}
where $\varepsilon_\eta \in [0,1]$ depends only on $\eta$ and on the path at time $t+h$, with $\varepsilon_\eta > 0$ for $\eta > 0$ and $\varepsilon_1 = 1$. For $\eta = 0$, the inequality is an equality.}

\medskip
\begin{proof}
Given the endpoints, one step acts on each position independently, so that it suffices to consider a single position with endpoint $\ve_i$. In the sampler, $\mu_t$ is the law of the state of this position given its committed endpoint; under the true posterior, $\mu_t = q_t(\cdot \mid \ve_i)$. The statement concerns this per-position law only, and does not control the dependencies between positions (Section~\ref{sec:corrector}). We write $q_t = q_t(\cdot \mid \ve_i)$, $q_{t+h} = q_{t+h}(\cdot \mid \ve_i)$, and $\va = \va_{t+h}$. For $\eta \in (0,1]$, let $k_\eta(\cdot \mid \vx)$ be the density of the corrector output $\gT^{t+h}_\eta(\vx)$ for an input $\vx \in \sS_K$, and let
\begin{equation}\label{eq:corrector-overlap}
  \varepsilon_\eta := \int_{\sS_K} \inf_{\vx \in \sS_K} k_\eta(\vs \mid \vx)\, \mathrm{d}\vs,
\end{equation}
with $\varepsilon_0 := 0$. Since $\varepsilon_\eta$ only involves the corrector at time $t+h$, it depends only on $\eta$ and $\va_{t+h}$. Moreover, one step from $\rvx_t$ returns a variable with density $k_\eta\bigl(\cdot \mid \psi^t_{t+h}(\rvx_t \mid \ve_i)\bigr) \ge \inf_{\vx} k_\eta(\cdot \mid \vx)$, whatever $\rvx_t$.
\paragraph{Positivity of $\varepsilon_\eta$.}
For $\eta = 1$, the corrector discards its input, so that $k_1(\cdot \mid \vx) = q_{t+h}$ for every $\vx$, and $\varepsilon_1 = 1$. For $\eta \in (0,1)$, the corrector normalizes $\vu = \vr + \vz$, where the retained mass $r_j = b_j\, g\, x_j$ depends on the input $\vx$, but the fresh mass $z_j \sim \Gamma(\eta\, a_j)$ does not. Since $r_j \le g$ whatever the input, all retained masses are below some $\delta > 0$ with probability $\mathbb{P}(g \le \delta) > 0$. As the density of $\vz$ is bounded below by some $m > 0$ on the box $[\delta, M]^K$, the density of $\vu$ is then bounded below by $\mathbb{P}(g \le \delta)\, m$ on $[2\delta, M]^K$, whatever the input. After normalization, $k_\eta(\cdot \mid \vx)$ is thus bounded below by a positive constant on a set of positive measure of $\sS_K$, uniformly in $\vx$, so that $\varepsilon_\eta > 0$. This bound is qualitative: since $\sum_j a_{t+h,j} = \alpha_{t+h} + c$ grows along the path, $\mathbb{P}(g \le \delta)$ can be small.

\paragraph{Contraction.}
Both stages preserve the path: $\psi^t_{t+h}$ pushes $q_t$ onto $q_{t+h}$ (Proposition~\ref{prop:exact-flow}), and the corrector leaves $q_{t+h}$ invariant (Section~\ref{sec:corrector}). Hence, if $\rvx_t \sim q_t$, then $\rvx_{t+h} \sim q_{t+h}$.

\emph{Case $\eta = 0$.} One step reduces to the bijection $\psi^t_{t+h}$, and the total-variation distance is invariant under bijections:
\begin{equation*}
    \|\mu_{t+h} - q_{t+h}\|_{\mathrm{TV}}
    = \|(\psi^t_{t+h})_\# \mu_t - (\psi^t_{t+h})_\# q_t\|_{\mathrm{TV}}
    = \|\mu_t - q_t\|_{\mathrm{TV}}.
\end{equation*}

\emph{Case $\eta = 1$.} One step returns $q_{t+h}$ whatever its input, so that $\mu_{t+h} = q_{t+h}$, and the inequality holds with $\varepsilon_1 = 1$.

\emph{Case $\eta \in (0,1)$.} If $\varepsilon_\eta = 1$, the step returns the same law whatever its input, and $\mu_{t+h} = q_{t+h}$. Otherwise, let $\rho := \varepsilon_\eta^{-1} \inf_{\vx} k_\eta(\cdot \mid \vx)$, a probability density. Since the one-step density from any $\rvx_t$ is at least $\varepsilon_\eta\, \rho$, the step can be written as a mixture: with probability $\varepsilon_\eta$, $\rvx_{t+h}$ is drawn from $\rho$, independently of $\rvx_t$; with probability $1 - \varepsilon_\eta$, it is drawn from a Markov kernel $R(\cdot \mid \rvx_t)$. The first component is the same whether $\rvx_t \sim \mu_t$ or $\rvx_t \sim q_t$, so that it cancels in the difference:
\begin{equation*}
    \mu_{t+h} - q_{t+h} = (1 - \varepsilon_\eta)\, (\mu_t - q_t)\, R.
\end{equation*}
Since a Markov kernel cannot increase the total-variation distance, $\|\mu_{t+h} - q_{t+h}\|_{\mathrm{TV}} \le (1 - \varepsilon_\eta)\, \|\mu_t - q_t\|_{\mathrm{TV}}$.
\end{proof}

The predictor alone thus preserves the discrepancy, and the contraction comes entirely from the fresh mass injected by the corrector.

\section{Evaluation Protocols}\label{ap:protocols}

We evaluate our samplers on two types of data: DNA sequence design and molecular graph generation.
For DNA design, we follow the evaluation protocol of Dirichlet Flow Matching \citep{DirichletFlowMating}, which includes three tasks: promoter design and unconditional enhancer generation on two datasets from fly brain cells \citep{janssens2022deepflybrain} and human melanoma cells \citep{atak2021deepmel2}. We use their pretrained models, with default parameters unless stated otherwise.
For molecular graph generation, we mainly follow the evaluation protocol of \citet{gdss}, adding the metric from \citet{polygraph}. We use two datasets, QM9 (with implicit hydrogens) and ZINC250K, and train one model for each.

\subsection{Promoter Design}

\textbf{Data.} The promoter dataset contains $100{,}000$ sequences of $1{,}024$ base pairs extracted from a human promoter database \citep{hon2017atlas}. Each sequence is annotated with Cap Analysis of Gene Expression (CAGE) signals \citep{shiraki2003cage} from the FANTOM5 promoter atlas \citep{forrest2014promoter}, which quantify the probability of transcription initiation at each base pair. Sequences from chromosomes 8 and 9 form the test set, and we use all other chromosomes for training. See Appendices C.4 and F.1 of \citet{avdeyev23a} for further details.

\textbf{Evaluation.} Following \citet{avdeyev23a} and \citet{DirichletFlowMating}, we generate one sequence per test profile and report the mean squared error (MSE) between the predicted regulatory activity of the generated sequence and that of the reference sequence for the same profile. Regulatory activity is given by the promoter-related predictions of \textsc{Sei} \citep{chen2022sei}, a model trained on a wide range of regulatory signals.

\textbf{Baselines.} DFM is our primary baseline, since our samplers generalize its sampling procedure. We also report linear flow matching (Linear FM), which replaces the Dirichlet path with a linear interpolant, diffusion baselines (Bit Diffusion, D3PM, and DDSM), and an autoregressive language model. All baselines share the architecture and training protocol designed for DDSM by \citet{avdeyev23a}, and we report results from \citet{DirichletFlowMating}.

\subsection{Unconditional Enhancer Generation}

\textbf{Data.} The enhancer datasets contain $104{,}665$ sequences from fly brain cells \citep{janssens2022deepflybrain} and $88{,}870$ sequences from human melanoma cells \citep{atak2021deepmel2}, all of length $500$. Each sequence carries a cell-type label determined from ATAC-seq data \citep{buenrostro2013atacseq}, among $81$ and $47$ cell types, respectively; these labels are not used for unconditional generation. We use the splits of \citet{DirichletFlowMating}, taken from \citet{Taskiran2023cell} and \citet{atak2021deepmel2}, with $83{,}726/10{,}505/10{,}434$ and $70{,}892/8{,}966/9{,}012$ sequences for training, validation, and test.

\textbf{Evaluation.} Each sampler generates $10{,}000$ sequences, whose distribution is compared with the data distribution using the Fr\'echet Biological Distance (FBD) of \citet{DirichletFlowMating}, the analog for DNA sequences of the Fr\'echet Inception Distance used for images.

\textbf{Baselines.} The \textsc{Random Sequence} baseline reports the FBD of sequences with uniformly random nucleotides. We also report Linear FM and an autoregressive language model. Baseline results are taken from \citet{DirichletFlowMating}.

\subsection{Molecular Graphs}

\textbf{Data.} We use two standard molecular graph benchmarks: QM9 \citep{ramakrishnan_quantum_2014, qm9}, with $133{,}885$ small molecules of up to $9$ heavy atoms of $4$ types, and ZINC250K \citep{zinc}, with $249{,}455$ drug-like molecules of up to $38$ heavy atoms of $9$ types. Following standard practice, molecules are kekulized, and hydrogen atoms are removed, so that bonds take one of three types (single, double, triple). Each atom and each pair of atoms is a categorical variable, with the absence of a bond as an additional edge category; each lives on its own simplex, and the probability path factorizes over all of them. We use the test splits of GDSS \citep{gdss}.

\textbf{Evaluation.} Each sampler generates $10{,}000$ molecules, which are compared with the test set using four metrics, all of which are lower-is-better: the \emph{invalid rate}, i.e., the percentage of generated molecules that are not chemically valid, without any post hoc correction; the Fr\'echet ChemNet Distance (FCD) \citep{fcd}, which compares molecules in the feature space of a pretrained chemical network; the maximum mean discrepancy with the Neighborhood Subgraph Pairwise Distance Kernel (NSPDK) \citep{nspdk}, which compares graph structures; and the PolyGraph Discrepancy (PGD) \citep{polygraph}, which approximates the Jensen--Shannon distance between the generated and reference distributions by training classifiers to distinguish them, and lies in $[0,1]$.

\textbf{Baselines.} On molecular graphs, we compare samplers rather than models: all configurations use the same trained denoiser, so that differences in performance are due to sampling alone. We compare DFM-VF with A\&M, and explore the design space of \Secref{sec:generalized-kernels}. This design space contains the sampler of UNSID \citep{unsid}, C\&R, as the corner $(\lambda = 0, \eta = 1)$: at each step, it draws a clean graph from the denoiser and renoises it independently of the current state (Appendix~\ref{ap:unsid}).

\subsection{Architectures and Training}

\textbf{DNA.} For all DNA experiments, we use the pretrained models of \citet{DirichletFlowMating}, so that our results differ from DFM only by the sampler. For promoter design, the model follows the architecture of DDSM \citep{avdeyev23a}. For the enhancer datasets, \citet{DirichletFlowMating} replace group normalization with layer normalization; the model consists of $20$ layers of 1D convolutions interleaved with time-embedding layers, cell-type embedding layers used for classifier-free guidance, and normalization layers. We refer to their source code for details.

\textbf{Molecular graphs.} We use the denoiser of \citet{unsid}, a graph neural network inspired by the GPS graph Transformer \citep{gps}. On ZINC250K, we train a model with the architecture and hyperparameters of \citet{unsid}, which takes the noisy state and the time as input. On QM9, where larger models saturate the metrics, we use a small model with $5$ layers, hidden node and edge representations of sizes $128$ and $64$, and about $1$M parameters. To sample with different schedules without retraining, this model uses the sufficient-statistic parameterization of \citet[Section~6]{unified_discrete_diffusion}: instead of $(\rvx_t, t)$, it takes as input, for each variable, the normalized evidence vector $\bm{\phi}_t$, with $\phi_{t,i} \propto q_t(\rvx_t \mid \ve_i)$, which is the softmax of $\alpha_t \log \rvx_t$ for the DFM path. Since the posterior depends on the noisy state and on $t$ only through these vectors, the same model serves all schedules. We train the models with AdamW, a batch size of $256$, and a learning rate of $5 \times 10^{-4}$.

\subsection{Sampling Parameters}\label{ap:sampling-params}

Our method only modifies sampling: the samplers differ by the conditional transport (vector field or quantile map), the parameters $\lambda$ and $\eta$, the schedule $\alpha_t$, and the number of function evaluations (NFE). On DNA, we keep the schedule from the reference implementation of DFM: a uniform grid in concentration up to $\alpha_{\max}$, as defined in Section~\ref{sec:ddm}. On molecular graphs, we use the logarithmic schedule of \citet{unsid}, $\alpha_t = -a \log(1-t)$, whose scale $a$ sets how fast the path concentrates. Table~\ref{tab:sampling-params} lists the values used for the results of \Secref{sec:experiments}.

\begin{table}[H]
    \centering
    \caption{Sampling parameters used for the results of \Secref{sec:experiments}.}
    \label{tab:sampling-params}
    \begin{sc}
    \begin{small}
    \begin{tabular}{lcc}
        \toprule
        Dataset & NFE & Schedule \\
        \midrule
        Promoter  & 100 & uniform, $\alpha_{\max} = 32$ \\
        Melanoma  & 100 & uniform, $\alpha_{\max} = 8$ \\
        Fly Brain & 100 & uniform, $\alpha_{\max} = 8$ \\
        QM9       & 128 & logarithmic, $a = 3$ \\
        ZINC250K  & 128 & logarithmic, $a = 6$ \\
        \bottomrule
    \end{tabular}
    \end{small}
    \end{sc}
\end{table}

\section{Additional Experiments and Detailed Results}\label{ap:experiment_details}

\subsection{Quantile Map vs.\ Vector Field}\label{ap:exp-transport}

We compare A\&M ($\lambda = \infty$, $\eta = 0$), which uses the quantile map, with DFM-VF, which integrates the vector field, with the same denoiser and the same schedule, as the schedule reaches larger concentrations: $\alpha_{\max}$ on DNA, and the scale $a$ of the logarithmic schedule on QM9. The two samplers perform equally as long as the vector field is stable, but the quantile map is faster and remains stable in the regimes where the vector field breaks down.

\begin{figure}[htbp]
    \centering
    \begin{subfigure}[b]{0.32\textwidth}
        \centering
        \includegraphics[width=\textwidth]{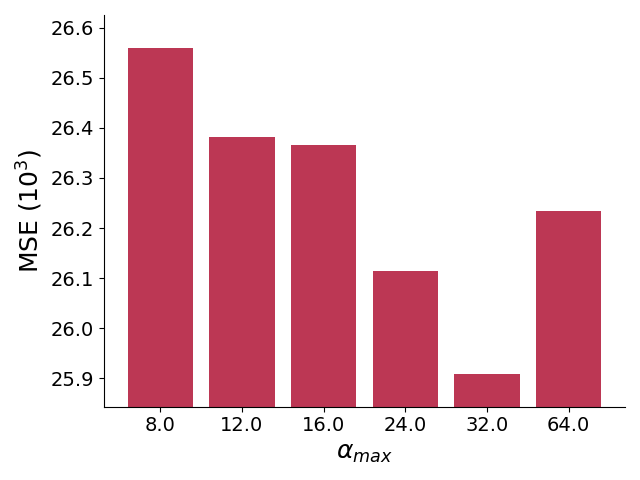}
        \caption{Promoter design (MSE)}
        \label{fig:alpha-max-qm-promoter}
    \end{subfigure}
    \hspace{1em}
    \begin{subfigure}[b]{0.32\textwidth}
        \centering
        \includegraphics[width=\textwidth]{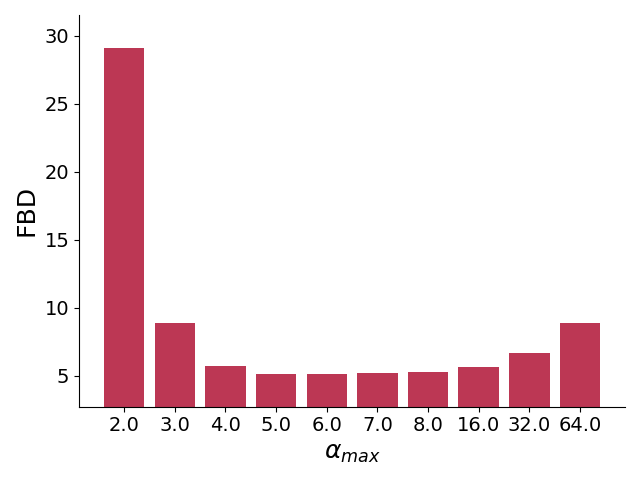}
        \caption{Melanoma (FBD)}
        \label{fig:alpha-max-qm-melanoma}
    \end{subfigure}
    \caption{Effect of $\alpha_{\max}$ on A\&M, which uses the quantile map (lower is better).}
    \label{fig:alpha-max-qm}
\end{figure}

\paragraph{Choice of $\alpha_{\max}$.}
The Dirichlet probability path reaches the target vertex only as $\alpha_t \to \infty$. In practice, sampling stops at a finite $\alpha_{\max}$, and the final state is decoded by taking $\arg\max_i x_{t,i}$. Under the true probability path, this decoding recovers the target vertex with the Voronoi probability $V_t$ (Appendix~\ref{ap:voronoi}), so that the decoding error $1 - V_t$ decreases with $\alpha_{\max}$ and increases with $K$. For $K = 4$, it is about $1.1\%$ for $\alpha_{\max} = 8$, as for the enhancer datasets, and below $10^{-9}$ for $\alpha_{\max} = 32$, as for promoter design; along the approximate reverse trajectory, we can expect it to be larger. Increasing $\alpha_{\max}$ reduces the decoding error but, at a fixed number of function evaluations, it also enlarges each sampling step, over which the posterior is held fixed. The best $\alpha_{\max}$ therefore results from a trade-off, which depends on the task and the model rather than on the number of categories, since all three DNA tasks have $K = 4$: it is large for promoter design and small for the enhancer datasets (\Figref{fig:alpha-max-qm}).

\begin{figure}[htbp]
    \centering
    \begin{subfigure}[b]{0.32\textwidth}
        \centering
        \includegraphics[width=\textwidth]{img/Promoter_DNA_alpha_max.png}
        \caption{Promoter design (MSE)}
        \label{fig:alpha-max-promoter}
    \end{subfigure}
    \hfill
    \begin{subfigure}[b]{0.32\textwidth}
        \centering
        \includegraphics[width=\textwidth]{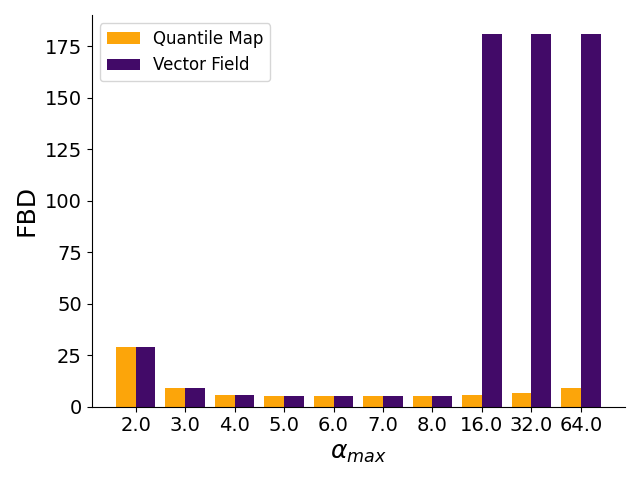}
        \caption{Melanoma (FBD)}
        \label{fig:alpha-max-melanoma}
    \end{subfigure}
    \hfill
    \begin{subfigure}[b]{0.32\textwidth}
        \centering
        \includegraphics[width=\textwidth]{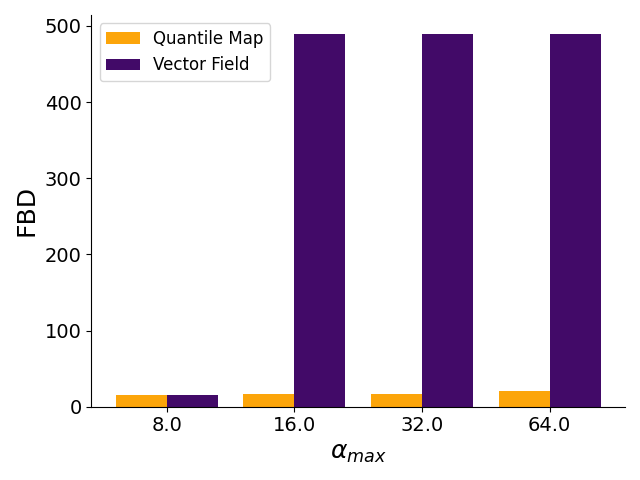}
        \caption{Fly Brain (FBD)}
        \label{fig:alpha-max-flybrain}
    \end{subfigure}
    \caption{Effect of $\alpha_{\max}$ on A\&M (quantile map, ours) and DFM-VF (vector field) (lower is better).}
    \label{fig:alpha-max}
\end{figure}

\begin{figure}[htbp]
    \centering
    \begin{subfigure}[b]{0.32\textwidth}
        \centering
        \includegraphics[width=\textwidth]{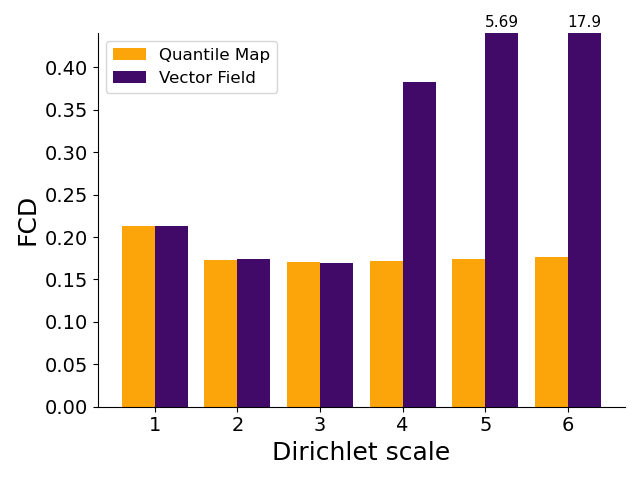}
        \caption{FCD}
        \label{fig:qm9-qm-vs-vf-fcd}
    \end{subfigure}
    \hfill
    \begin{subfigure}[b]{0.32\textwidth}
        \centering
        \includegraphics[width=\textwidth]{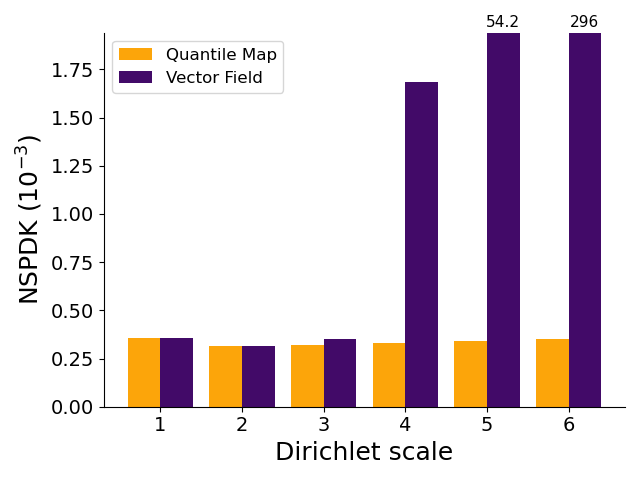}
        \caption{NSPDK}
        \label{fig:qm9-qm-vs-vf-nspdk}
    \end{subfigure}
    \hfill
    \begin{subfigure}[b]{0.32\textwidth}
        \centering
        \includegraphics[width=\textwidth]{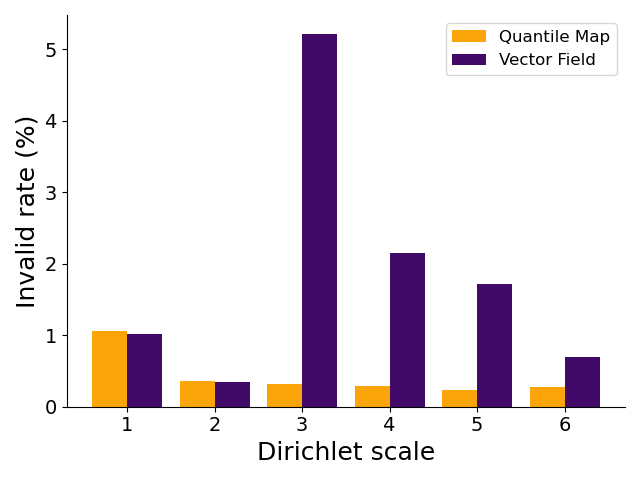}
        \caption{Invalid rate}
        \label{fig:qm9-qm-vs-vf-invalid}
    \end{subfigure}
    \caption{A\&M (quantile map, ours) vs.\ DFM-VF (vector field) on QM9, for increasing scale $a$ of the logarithmic schedule (NFE $= 128$, lower is better).}
    \label{fig:qm9-qm-vs-vf}
\end{figure}

\paragraph{Results.}
For small values of $\alpha_{\max}$ and $a$, the two samplers perform equally (Tables~\ref{tab:alpha-max} and~\ref{tab:qm9-vf-vs-qm}, Figures~\ref{fig:alpha-max} and~\ref{fig:qm9-qm-vs-vf}): the Euler error of the vector field is of second order and remains negligible, so that the quantile map is not intrinsically more accurate. As the schedule reaches larger concentrations, the vector field degrades and eventually collapses, on DNA and on QM9 alike, whereas the quantile map remains stable. This matters when the best schedule is concentrated: on promoter design, the quantile map performs best at $\alpha_{\max} = 32$, well beyond the point where the vector field degrades ($\alpha_{\max} \ge 12$), and on QM9, the vector field already degrades at the schedule we use ($a = 3$).

\begin{table}[H]
    \centering
    \caption{Effect of $\alpha_{\max}$ on A\&M (quantile map) and DFM-VF (vector field), at NFE $= 100$ (lower is better). Identical values for DFM-VF indicate collapsed runs.}
    \label{tab:alpha-max}
    \begin{sc}
    \begin{small}
    \setlength{\tabcolsep}{3pt}
    \begin{subtable}[b]{0.32\textwidth}
        \centering
        \begin{tabular}{lcc}
        \toprule
        $\alpha_{\max}$ & A\&M & DFM-VF \\
        \midrule
        8  & $26.6 \pm 0.5$ & $26.8 \pm 0.5$ \\
        12 & $26.4 \pm 0.7$ & $35.7 \pm 0.6$ \\
        16 & $26.4 \pm 0.6$ & $49.7 \pm 0.3$ \\
        24 & $26.1 \pm 0.5$ & $67.4 \pm 0.4$ \\
        32 & $25.9 \pm 0.7$ & $66.3 \pm 0.4$ \\ 
        64 & $26.2 \pm 0.0$ & $66.6 \pm 0.4$ \\ 
        \bottomrule
        \end{tabular}
        \caption{Promoter design, MSE ($\times 10^{-3}$)}
        \label{tab:alpha-max-promoter}
    \end{subtable}
    \hfill
    \begin{subtable}[b]{0.32\textwidth}
        \centering
        \begin{tabular}{lcc}
        \toprule
        $\alpha_{\max}$ & A\&M & DFM-VF \\
        \midrule
        2  & $\phantom{0}29.1 \pm 0.4$ & $\phantom{0}29.1 \pm 0.4$ \\
        3  & $\phantom{00}8.9 \pm 0.1$ & $\phantom{00}8.9 \pm 0.1$ \\
        4  & $\phantom{00}5.7 \pm 0.2$ & $\phantom{00}5.7 \pm 0.2$ \\
        5  & $\phantom{00}5.2 \pm 0.2$ & $\phantom{00}5.1 \pm 0.3$ \\
        6  & $\phantom{00}5.1 \pm 0.2$ & $\phantom{00}5.1 \pm 0.2$ \\
        7  & $\phantom{00}5.2 \pm 0.3$ & $\phantom{00}5.2 \pm 0.2$ \\
        8  & $\phantom{00}5.3 \pm 0.2$ & $\phantom{00}5.2 \pm 0.3$ \\
        16 & $\phantom{00}5.7 \pm 0.3$ & $181.2 \pm 0.5$ \\
        32 & $\phantom{00}6.6 \pm 0.3$ & $181.2 \pm 0.5$ \\
        64 & $\phantom{00}8.9 \pm 0.4$ & $181.2 \pm 0.5$ \\
        \bottomrule
        \end{tabular}
        \caption{Melanoma, FBD}
        \label{tab:alpha-max-melanoma}
    \end{subtable}
    \hfill
    \begin{subtable}[b]{0.32\textwidth}
        \centering
        \begin{tabular}{lcc}
        \toprule
        $\alpha_{\max}$ & A\&M & DFM-VF \\
        \midrule
        8  & $15.7 \pm 0.4$ & $\phantom{0}15.7 \pm 0.4$ \\
        16 & $16.2 \pm 0.6$ & $489.9 \pm 3.9$ \\
        32 & $17.2 \pm 0.5$ & $489.9 \pm 3.9$ \\
        64 & $20.7 \pm 0.0$ & $489.9 \pm 3.9$ \\ 
        \bottomrule
        \end{tabular}
        \caption{Fly Brain, FBD}
        \label{tab:alpha-max-flybrain}
    \end{subtable}
    \end{small}
    \end{sc}
\end{table}

\begin{table}[H]
    \centering
    \caption{A\&M (quantile map) vs.\ DFM-VF (vector field) on QM9, for increasing scale $a$ of the logarithmic schedule (NFE $= 128$, lower is better).}
    \label{tab:qm9-vf-vs-qm}
    \begin{sc}
    \begin{small}
    \begin{tabular}{lcccccc}
        \toprule
        & \multicolumn{2}{c}{FCD} & \multicolumn{2}{c}{NSPDK ($\times 10^{-3}$)} & \multicolumn{2}{c}{Invalid (\%)} \\
        \cmidrule(lr){2-3} \cmidrule(lr){4-5} \cmidrule(lr){6-7}
        $a$ & A\&M & DFM-VF & A\&M & DFM-VF & A\&M & DFM-VF \\
        \midrule
        1 & $0.212$ & $\phantom{0}0.213$ & $0.355$ & $\phantom{00}0.355$ & $1.06$ & $1.02$ \\
        2 & $0.173$ & $\phantom{0}0.174$ & $0.314$ & $\phantom{00}0.317$ & $0.36$ & $0.35$ \\
        3 & $0.170$ & $\phantom{0}0.170$ & $0.321$ & $\phantom{00}0.354$ & $0.32$ & $5.22$ \\
        4 & $0.172$ & $\phantom{0}0.383$ & $0.329$ & $\phantom{00}1.687$ & $0.29$ & $2.15$ \\
        5 & $0.174$ & $\phantom{0}5.690$ & $0.341$ & $\phantom{0}54.200$ & $0.24$ & $1.72$ \\
        6 & $0.177$ & $17.871$ & $0.353$ & $296.484$ & $0.28$ & $0.69$ \\
        \bottomrule
    \end{tabular}
    \end{small}
    \end{sc}
\end{table}

\subsubsection{Numerical Instability of the Vector Field}\label{ap:dfm-instability}

The collapse of DFM-VF for large $\alpha_{\max}$ in Table~\ref{tab:alpha-max} and for large $a$ in Table~\ref{tab:qm9-vf-vs-qm} is due to the underflow described in Appendix~\ref{ap:vf-numerics}: when $\alpha_t$ is large and $x_{t,i}$ is small, the factor $x_{t,i}^{\alpha_t}$ in the denominator of \Eqref{eq:vectorfield} becomes subnormal in single precision, so that $C$ overflows to infinity. The vector field then becomes NaN, which propagates through the network to all subsequent steps and makes the whole sampling collapse. The quantile map never forms this ratio: it only evaluates a Beta CDF and its inverse, and rescales the other coordinates.

\subsubsection{Sampling Time}\label{ap:sampling-time}

We report the wall-clock time, in seconds, to generate $10{,}000$ samples (Table~\ref{tab:time}). We ran the DNA experiments on a single NVIDIA GeForce RTX 3090 with a single CPU, and the QM9 experiments on an NVIDIA TITAN RTX. The quantile map is $1.4$ to $1.7$ times faster on all datasets because it replaces the derivative of the incomplete Beta function, estimated by finite differences, with one evaluation of a Beta CDF and its inverse. The gain is largest on QM9, presumably because the small denoiser makes the conditional transport a larger share of the total sampling cost.

\begin{table}[H]
    \centering
    \caption{Wall-clock time (seconds) to generate $10{,}000$ samples with DFM-VF (vector field) and A\&M (quantile map, ours).}
    \label{tab:time}
    \begin{sc}
    \begin{small}
    \begin{tabular}{lcc}
        \toprule
        Dataset & DFM-VF & A\&M \\
        \midrule
        Promoter  & $1150.8 \pm 4.7$ & $834.2 \pm 5.8$ \\
        Melanoma  & $\phantom{0}624.5 \pm 0.1$ & $441.9 \pm 1.6$ \\
        Fly Brain & $\phantom{0}724.1 \pm 1.1$ & $511.1 \pm 1.7$ \\
        QM9       & $\phantom{00}87.7 \pm 1.9$ & $\phantom{0}51.8 \pm 0.5$ \\
        \bottomrule
    \end{tabular}
    \end{small}
    \end{sc}
\end{table}

\subsection{Design Space Evaluation}\label{ap:results}

Starting from C\&M ($\lambda = 0$, $\eta = 0$), we vary one parameter at a time: $\eta$ along the corrector axis, with $\lambda = 0$, from C\&M to C\&R; and $\lambda$ along the sampling--averaging axis, with $\eta = 0$, from C\&M to A\&M. All configurations use the same trained denoiser.

\paragraph{A small corrector helps.} The best distribution metrics are obtained with a small corrector, $\eta \in \{0.05, 0.25\}$, on all datasets (Tables~\ref{tab:dna-eta}, \ref{tab:qm9-eta}, and~\ref{tab:zinc-eta}). In particular, $\eta = 0.05$ improves on C\&M ($\eta = 0$) for every dataset and every metric, and on C\&R ($\eta = 1$) for every metric except the invalid rate. Larger values of $\eta$ keep the invalid rate low on molecular graphs, but degrade the distribution metrics toward those of C\&R. This is consistent with the role of the corrector: each thinning step pulls the iterate back toward the conditional path (Proposition~\ref{prop:contraction}), which plausibly repairs local errors such as invalid valences, but it also discards a fraction $\eta$ of the information carried by $\rvx_t$, which the denoiser must recover at the next step. The best configuration, a deterministic transport followed by a small corrector, lies outside the SDM family, which contains no deterministic transport but the linear interpolant (Appendix~\ref{ap:SDM}). Since all samplers share the same denoiser, this improvement requires no retraining.

\paragraph{$\lambda$ has no consistent effect.} The effect of $\lambda$ is small, often within one standard deviation on DNA, and the best value changes across datasets and metrics (Tables~\ref{tab:dna-lambda}, \ref{tab:qm9-lambda}, and~\ref{tab:zinc-lambda}).

\begin{table}[H]
    \centering
    \caption{Effect of $\eta$ on DNA, from C\&M ($\eta = 0$) to C\&R ($\eta = 1$), with $\lambda = 0$ (lower is better).}
    \label{tab:dna-eta}
    \begin{sc}
    \begin{small}
    \begin{subtable}[b]{0.31\textwidth}
        \centering
        \begin{tabular}{lc}
        \toprule
        $\eta$ & MSE ($\times 10^{-3}$) \\
        \midrule
        0    & $27.0 \pm 0.2$ \\
        0.05 & $26.3 \pm 0.3$ \\
        0.25 & $\mathbf{26.1} \pm 0.3$ \\
        0.5  & $27.3 \pm 0.2$ \\
        0.75 & $28.7 \pm 0.5$ \\
        0.95 & $29.5 \pm 0.2$ \\
        1    & $29.8 \pm 0.3$ \\
        \bottomrule
        \end{tabular}
        \caption{Promoter design}
        \label{tab:dna-eta-promoter}
    \end{subtable}
    \hfill
    \begin{subtable}[b]{0.31\textwidth}
        \centering
        \begin{tabular}{lc}
        \toprule
        $\eta$ & FBD \\
        \midrule
        0    & $\phantom{0}5.4 \pm 0.0$ \\ 
        0.05 & $\phantom{0}\mathbf{4.4} \pm 0.5$ \\
        0.25 & $11.0 \pm 0.4$ \\
        0.5  & $24.2 \pm 0.4$ \\
        0.75 & $36.6 \pm 0.6$ \\
        0.95 & $43.8 \pm 1.0$ \\
        1    & $45.7 \pm 0.5$ \\
        \bottomrule
        \end{tabular}
        \caption{Melanoma}
        \label{tab:dna-eta-melanoma}
    \end{subtable}
    \hfill
    \begin{subtable}[b]{0.31\textwidth}
        \centering
        \begin{tabular}{lc}
        \toprule
        $\eta$ & FBD \\
        \midrule
        0    & $15.9 \pm 0.5$ \\
        0.05 & $\mathbf{15.3} \pm 0.8$ \\
        0.25 & $17.3 \pm 1.2$ \\
        0.5  & $21.3 \pm 0.2$ \\
        0.75 & $24.6 \pm 1.2$ \\
        0.95 & $26.4 \pm 0.7$ \\
        1    & $28.4 \pm 0.6$ \\
        \bottomrule
        \end{tabular}
        \caption{Fly Brain}
        \label{tab:dna-eta-flybrain}
    \end{subtable}
    \end{small}
    \end{sc}
\end{table}

\begin{table}[H]
    \centering
    \caption{Effect of $\lambda$ on DNA, from C\&M ($\lambda = 0$) to A\&M ($\lambda = \infty$), with $\eta = 0$ (lower is better).}
    \label{tab:dna-lambda}
    \begin{sc}
    \begin{small}
    \begin{subtable}[b]{0.31\textwidth}
        \centering
        \begin{tabular}{lc}
        \toprule
        $\lambda$ & MSE ($\times 10^{-3}$) \\
        \midrule
        0        & $27.0 \pm 0.2$ \\
        0.1      & $27.2 \pm 0.1$ \\
        1        & $26.8 \pm 0.3$ \\
        10       & $26.7 \pm 0.1$ \\
        100      & $26.9 \pm 0.2$ \\
        $\infty$ & $\mathbf{26.2} \pm 0.5$ \\ 
        \bottomrule
        \end{tabular}
        \caption{Promoter design}
        \label{tab:dna-lambda-promoter}
    \end{subtable}
    \hfill
    \begin{subtable}[b]{0.31\textwidth}
        \centering
        \begin{tabular}{lc}
        \toprule
        $\lambda$ & FBD \\
        \midrule
        0        & $5.4 \pm 0.0$ \\
        0.1      & $\mathbf{5.1} \pm 0.1$ \\
        1        & $\mathbf{5.1} \pm 0.3$ \\
        10       & $\mathbf{5.1} \pm 0.3$ \\
        100      & $\mathbf{5.1} \pm 0.3$ \\
        $\infty$ & $5.3 \pm 0.2$ \\
        \bottomrule
        \end{tabular}
        \caption{Melanoma}
        \label{tab:dna-lambda-melanoma}
    \end{subtable}
    \hfill
    \begin{subtable}[b]{0.31\textwidth}
        \centering
        \begin{tabular}{lc}
        \toprule
        $\lambda$ & FBD \\
        \midrule
        0        & $15.9 \pm 0.5$ \\
        0.1      & $15.5 \pm 0.9$ \\
        1        & $15.2 \pm 0.6$ \\
        10       & $\mathbf{14.8} \pm 0.4$ \\
        100      & $14.9 \pm 0.4$ \\
        $\infty$ & $15.7 \pm 0.4$ \\
        \bottomrule
        \end{tabular}
        \caption{Fly Brain}
        \label{tab:dna-lambda-flybrain}
    \end{subtable}
    \end{small}
    \end{sc}
\end{table}

\begin{figure}[htbp]
    \centering
    \begin{subfigure}[b]{0.24\textwidth}
        \centering
        \includegraphics[width=\textwidth]{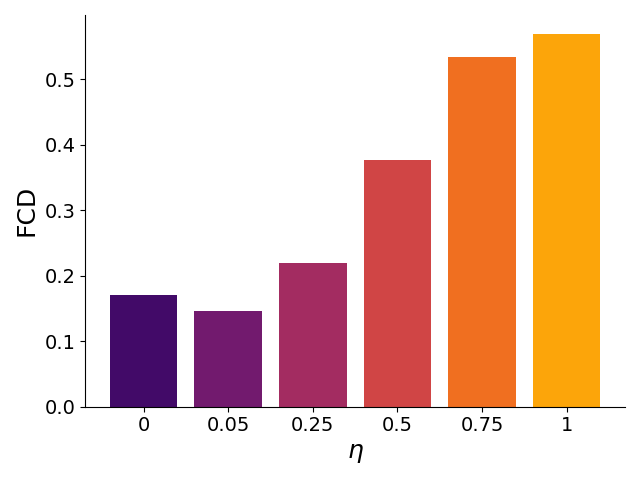}
        \caption{FCD}
    \end{subfigure}
    \hfill
    \begin{subfigure}[b]{0.24\textwidth}
        \centering
        \includegraphics[width=\textwidth]{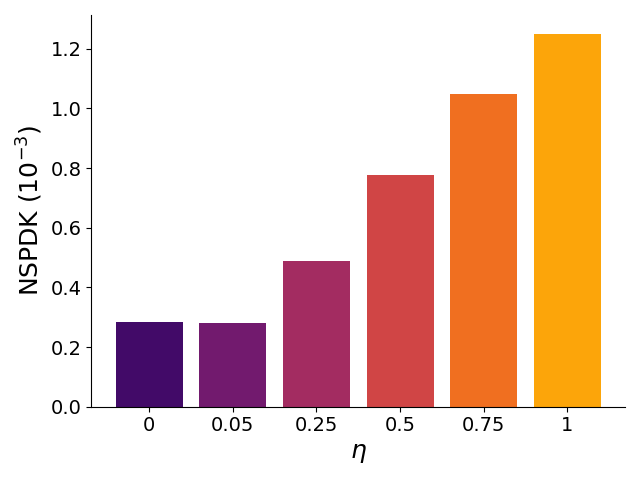}
        \caption{NSPDK}
    \end{subfigure}
    \hfill
    \begin{subfigure}[b]{0.24\textwidth}
        \centering
        \includegraphics[width=\textwidth]{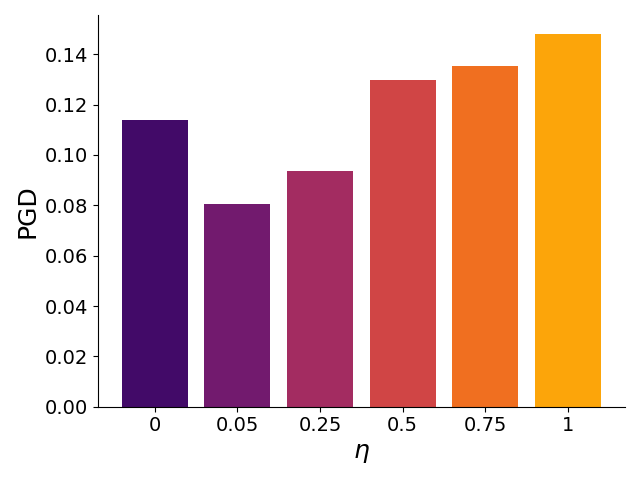}
        \caption{PGD}
    \end{subfigure}
    \hfill
    \begin{subfigure}[b]{0.24\textwidth}
        \centering
        \includegraphics[width=\textwidth]{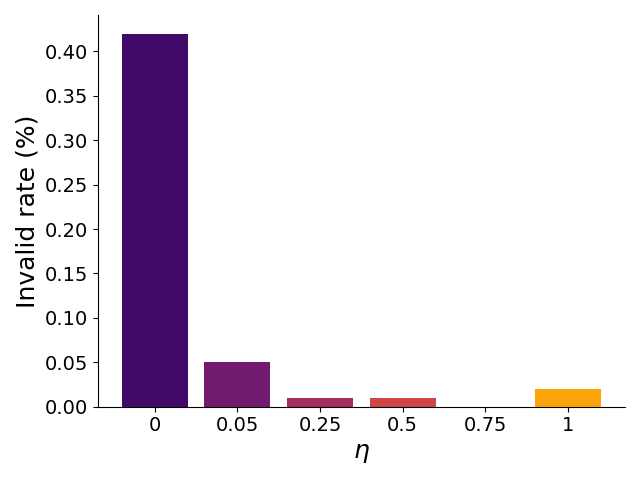}
        \caption{Invalid rate}
    \end{subfigure}
    \caption{Effect of $\eta$ on QM9, from C\&M ($\eta = 0$) to C\&R ($\eta = 1$), with $\lambda = 0$ ($a = 3$, NFE $= 128$, lower is better).}
    \label{fig:qm9-eta}
\end{figure}

\begin{table}[H]
    \centering
    \caption{Effect of $\eta$ on QM9, from C\&M ($\eta = 0$) to C\&R ($\eta = 1$), with $\lambda = 0$ ($a = 3$, NFE $= 128$, lower is better).}
    \label{tab:qm9-eta}
    \begin{sc}
    \begin{small}
    \begin{tabular}{lcccc}
        \toprule
        $\eta$ & FCD & NSPDK ($\times 10^{-3}$) & PGD & Invalid (\%) \\
        \midrule
        0    & 0.171          & 0.285          & 0.114          & 0.42          \\
        0.05 & \textbf{0.146} & \textbf{0.279} & \textbf{0.080} & 0.05          \\
        0.25 & 0.220          & 0.489          & 0.094          & 0.01          \\
        0.5  & 0.377          & 0.777          & 0.130          & 0.01          \\
        0.75 & 0.534          & 1.047          & 0.135          & \textbf{0.00} \\
        1    & 0.569          & 1.251          & 0.148          & 0.02          \\
        \bottomrule
    \end{tabular}
    \end{small}
    \end{sc}
\end{table}

\begin{figure}[htbp]
    \centering
    \begin{subfigure}[b]{0.24\textwidth}
        \centering
        \includegraphics[width=\textwidth]{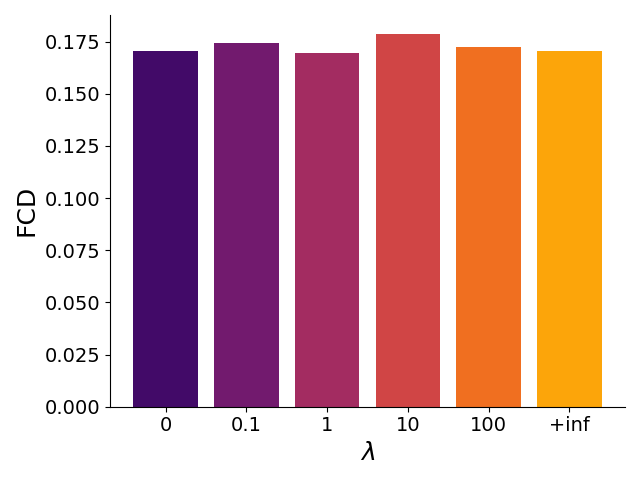}
        \caption{FCD}
    \end{subfigure}
    \hfill
    \begin{subfigure}[b]{0.24\textwidth}
        \centering
        \includegraphics[width=\textwidth]{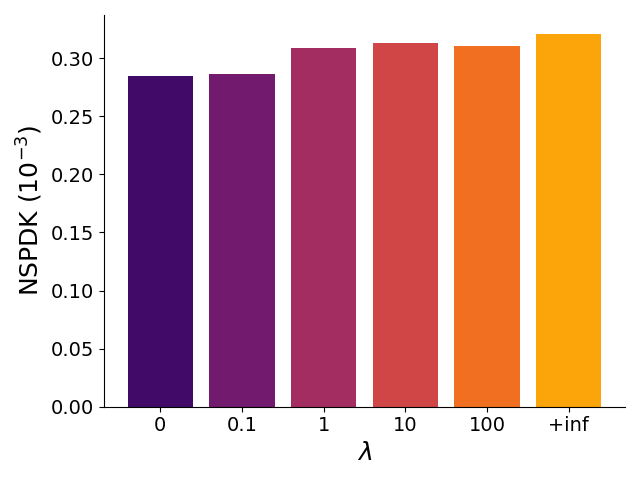}
        \caption{NSPDK}
    \end{subfigure}
    \hfill
    \begin{subfigure}[b]{0.24\textwidth}
        \centering
        \includegraphics[width=\textwidth]{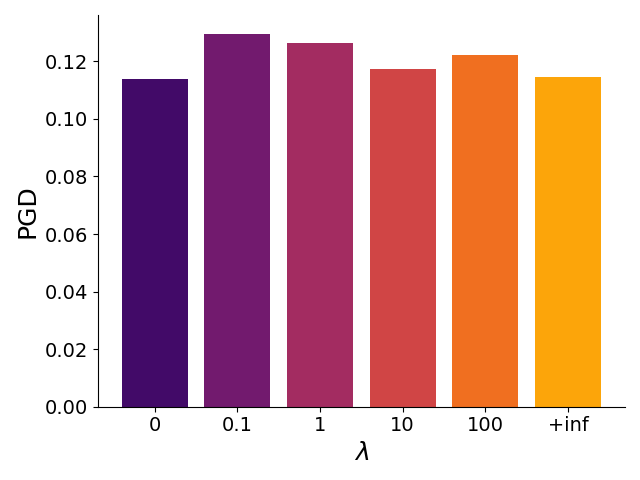}
        \caption{PGD}
    \end{subfigure}
    \hfill
    \begin{subfigure}[b]{0.24\textwidth}
        \centering
        \includegraphics[width=\textwidth]{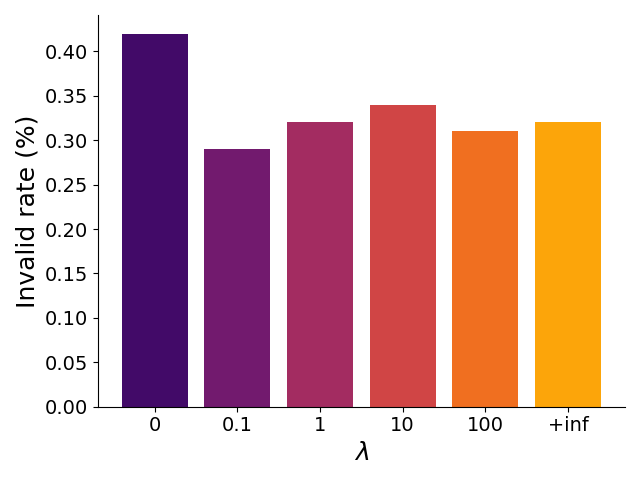}
        \caption{Invalid rate}
    \end{subfigure}
    \caption{Effect of $\lambda$ on QM9, from C\&M ($\lambda = 0$) to A\&M ($\lambda = \infty$), with $\eta = 0$ ($a = 3$, NFE $= 128$, lower is better).}
    \label{fig:qm9-lambda}
\end{figure}

\begin{table}[H]
    \centering
    \caption{Effect of $\lambda$ on QM9, from C\&M ($\lambda = 0$) to A\&M ($\lambda = \infty$), with $\eta = 0$ ($a = 3$, NFE $= 128$, lower is better).}
    \label{tab:qm9-lambda}
    \begin{sc}
    \begin{small}
    \begin{tabular}{lcccc}
        \toprule
        $\lambda$ & FCD & NSPDK ($\times 10^{-3}$) & PGD & Invalid (\%) \\
        \midrule
        0        & 0.171          & \textbf{0.285} & \textbf{0.114} & 0.42          \\
        0.1      & 0.174          & 0.286          & 0.130          & \textbf{0.29} \\
        1        & \textbf{0.170} & 0.309          & 0.126          & 0.32          \\
        10       & 0.179          & 0.313          & 0.117          & 0.34          \\
        100      & 0.172          & 0.310          & 0.122          & 0.31          \\
        $\infty$ & \textbf{0.170} & 0.321          & \textbf{0.114} & 0.32          \\
        \bottomrule
    \end{tabular}
    \end{small}
    \end{sc}
\end{table}

\begin{figure}[htbp]
    \centering
    \begin{subfigure}[b]{0.24\textwidth}
        \centering
        \includegraphics[width=\textwidth]{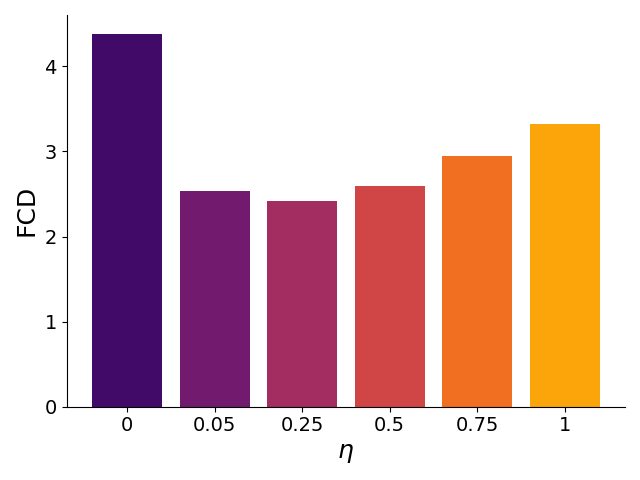}
        \caption{FCD}
    \end{subfigure}
    \hfill
    \begin{subfigure}[b]{0.24\textwidth}
        \centering
        \includegraphics[width=\textwidth]{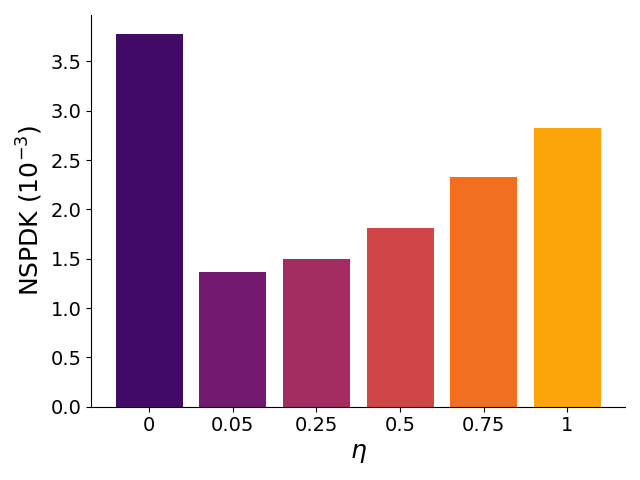}
        \caption{NSPDK}
    \end{subfigure}
    \hfill
    \begin{subfigure}[b]{0.24\textwidth}
        \centering
        \includegraphics[width=\textwidth]{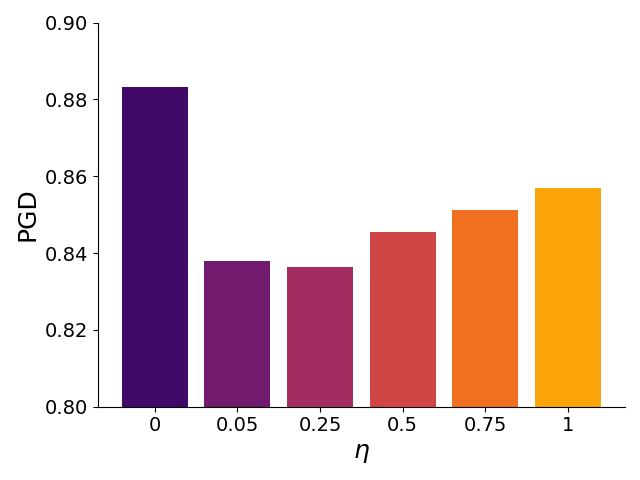}
        \caption{PGD}
    \end{subfigure}
    \hfill
    \begin{subfigure}[b]{0.24\textwidth}
        \centering
        \includegraphics[width=\textwidth]{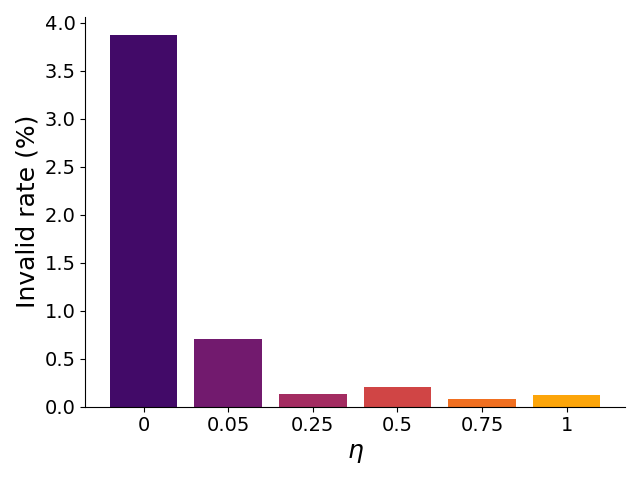}
        \caption{Invalid rate}
    \end{subfigure}
    \caption{Effect of $\eta$ on ZINC250K, from C\&M ($\eta = 0$) to C\&R ($\eta = 1$), with $\lambda = 0$ ($a = 6$, NFE $= 128$, lower is better).}
    \label{fig:zinc-eta}
\end{figure}

\begin{table}[H]
    \centering
    \caption{Effect of $\eta$ on ZINC250K, from C\&M ($\eta = 0$) to C\&R ($\eta = 1$), with $\lambda = 0$ ($a = 6$, NFE $= 128$, lower is better).}
    \label{tab:zinc-eta}
    \begin{sc}
    \begin{small}
    \begin{tabular}{lcccc}
        \toprule
        $\eta$ & FCD & NSPDK ($\times 10^{-3}$) & PGD & Invalid (\%) \\
        \midrule
        0    & 4.383          & 3.782          & 0.883          & 3.87          \\
        0.05 & 2.540          & \textbf{1.368} & 0.838          & 0.71          \\
        0.25 & \textbf{2.414} & 1.497          & \textbf{0.836} & 0.13          \\
        0.5  & 2.590          & 1.809          & 0.845          & 0.21          \\
        0.75 & 2.949          & 2.333          & 0.851          & \textbf{0.08} \\
        1    & 3.325          & 2.830          & 0.857          & 0.12          \\
        \bottomrule
    \end{tabular}
    \end{small}
    \end{sc}
\end{table}

\begin{figure}[htbp]
    \centering
    \begin{subfigure}[b]{0.24\textwidth}
        \centering
        \includegraphics[width=\textwidth]{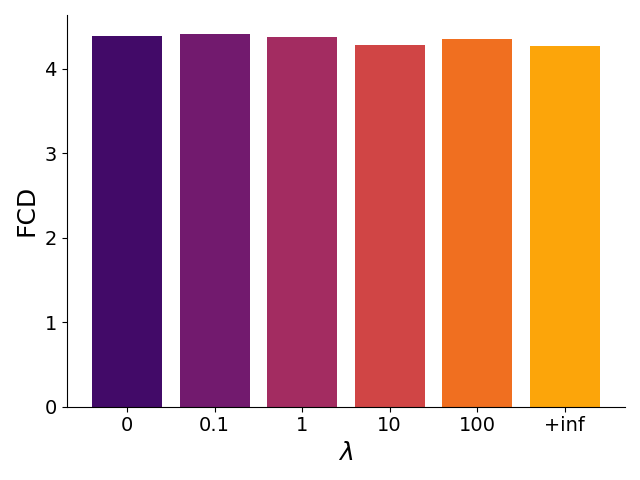}
        \caption{FCD}
    \end{subfigure}
    \hfill
    \begin{subfigure}[b]{0.24\textwidth}
        \centering
        \includegraphics[width=\textwidth]{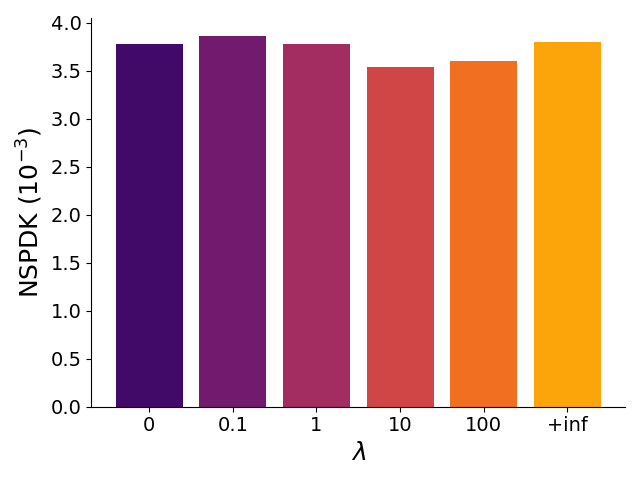}
        \caption{NSPDK}
    \end{subfigure}
    \hfill
    \begin{subfigure}[b]{0.24\textwidth}
        \centering
        \includegraphics[width=\textwidth]{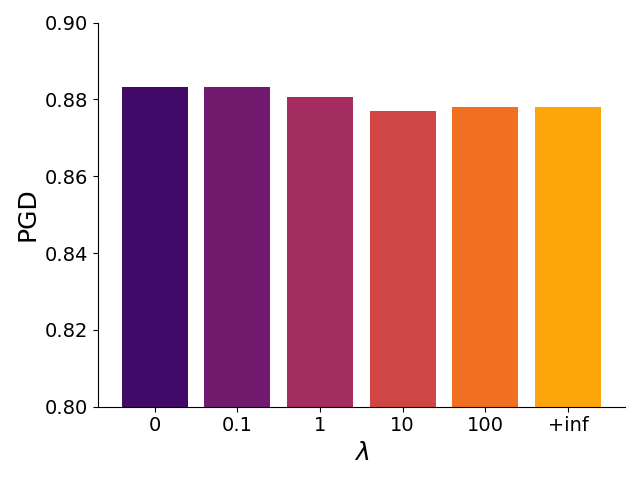}
        \caption{PGD}
    \end{subfigure}
    \hfill
    \begin{subfigure}[b]{0.24\textwidth}
        \centering
        \includegraphics[width=\textwidth]{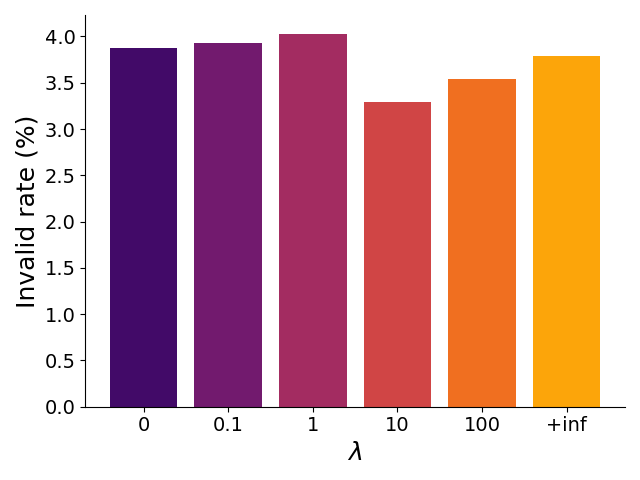}
        \caption{Invalid rate}
    \end{subfigure}
    \caption{Effect of $\lambda$ on ZINC250K, from C\&M ($\lambda = 0$) to A\&M ($\lambda = \infty$), with $\eta = 0$ ($a = 6$, NFE $= 128$, lower is better).}
    \label{fig:zinc-lambda}
\end{figure}

\begin{table}[H]
    \centering
    \caption{Effect of $\lambda$ on ZINC250K, from C\&M ($\lambda = 0$) to A\&M ($\lambda = \infty$), with $\eta = 0$ ($a = 6$, NFE $= 128$, lower is better).}
    \label{tab:zinc-lambda}
    \begin{sc}
    \begin{small}
    \begin{tabular}{lcccc}
        \toprule
        $\lambda$ & FCD & NSPDK ($\times 10^{-3}$) & PGD & Invalid (\%) \\
        \midrule
        0        & 4.383          & 3.782          & 0.883          & 3.87          \\
        0.1      & 4.417          & 3.861          & 0.883          & 3.93          \\
        1        & 4.375          & 3.782          & 0.881          & 4.03          \\
        10       & 4.284          & \textbf{3.538} & \textbf{0.877} & \textbf{3.29} \\
        100      & 4.353          & 3.602          & 0.878          & 3.54          \\
        $\infty$ & \textbf{4.268} & 3.802          & 0.878          & 3.79          \\
        \bottomrule
    \end{tabular}
    \end{small}
    \end{sc}
\end{table}

\subsection{Comparison with Additional Baselines}\label{ap:baselines}

Table~\ref{tab:combined_evaluation_ap} complements Table~\ref{tab:combined_evaluation} with the baselines reported by \citet{DirichletFlowMating}, which use the same architecture but different training procedures.

\begin{table}[H]
    \centering
    \caption{DNA sequence generation, with additional baselines from \citet{DirichletFlowMating} (lower is better). (a)~Promoter design: MSE between the predicted regulatory activities of generated and reference sequences. (b)~Unconditional enhancer generation: FBD on Melanoma (MEL.) and Fly Brain (F.B.). The samplers below the line share the same pretrained model and the settings of Table~\ref{tab:combined_evaluation}.}
    \label{tab:combined_evaluation_ap}
    \begin{sc}
    \begin{small}
    \begin{subtable}[b]{0.48\textwidth}
        \centering
        \begin{tabular}{lcc}
        \toprule
        Method & MSE ($\times 10^{-3}$) & NFE \\
        \midrule
        Bit Diff.\ (bit)     & 41.4 & 100 \\
        Bit Diff.\ (one-hot) & 39.5 & 100 \\
        D3PM-uniform         & 37.5 & 100 \\
        DDSM                 & 33.4 & 100 \\
        Language Model       & 33.3 & 1024 \\
        Linear FM            & 28.1 & 100 \\
        \midrule
        C\&R (UNSID)         & 29.8 & 100 \\
        DFM-VF ($\alpha_{\max}=8$) & 26.9 & 100 \\ 
        A\&M (ours)          & \textbf{25.9} & 100 \\ 
        GDFM (ours)          & 26.1 & 100 \\
        \bottomrule
        \end{tabular}
        \caption{Promoter design}
        \label{tab:promoter-design_ap}
    \end{subtable}
    \hfill
    \begin{subtable}[b]{0.48\textwidth}
        \centering
        \begin{tabular}{lccc}
        \toprule
        Method & MEL.\ FBD & F.B.\ FBD & NFE \\
        \midrule
        Random Seq.    & 622.8 & 876.0 & -- \\ 
        Language Model & 36.0  & 25.2  & 500 \\
        Linear FM      & 19.6  & 15.0  & 100 \\
        \midrule
        C\&R (UNSID)   & 45.7  & 28.4  & 100 \\
        DFM-VF         & 5.3   & 15.7  & 100 \\
        A\&M (ours)    & 5.3   & 15.7  & 100 \\
        GDFM (ours)    & \textbf{4.4} & 15.3 & 100 \\
        \bottomrule
        \end{tabular}
        \caption{Unconditional enhancer generation}
        \label{tab:enhancer-design_ap}
    \end{subtable}
    \end{small}
    \end{sc}
\end{table}

\subsection{Off-Axis Sampling}\label{ap:result_off_axes}

We run two small experiments away from the axes of the design space, with $\eta = \lambda > 0$, and compare them with the $\eta$ axis ($\lambda = 0$) at the same $\eta$ (Tables~\ref{tab:eta_eq_lambda_promo} and~\ref{tab:eta_eq_lambda_qm9}). For $\eta = \lambda = 0.05$, performance is close to the best on-axis configurations, but it degrades quickly as $\eta = \lambda$ grows, much faster than along the $\eta$ axis.

\begin{table}[H]
    \centering
    \caption{Promoter design away from the axes ($\eta = \lambda$), compared with the $\eta$ axis ($\lambda = 0$), at NFE $= 100$ (MSE $\times 10^{-3}$, lower is better).}
    \label{tab:eta_eq_lambda_promo}
    \begin{sc}
    \begin{small}
    \begin{tabular}{lcc}
        \toprule
        $\eta$ & $\lambda = \eta$ & $\lambda = 0$ \\
        \midrule
        0.05 & $26.2 \pm 0.4$ & $26.3 \pm 0.3$ \\
        0.25 & $33.7 \pm 0.2$ & $26.1 \pm 0.3$ \\
        0.5  & $40.4 \pm 0.1$ & $27.3 \pm 0.2$ \\
        0.75 & $43.6 \pm 0.4$ & $28.7 \pm 0.5$ \\
        1    & $44.9 \pm 0.4$ & $29.8 \pm 0.3$ \\
        \bottomrule
    \end{tabular}
    \end{small}
    \end{sc}
\end{table}

\begin{table}[H]
    \centering
    \caption{QM9 away from the axes ($\eta = \lambda$), compared with the $\eta$ axis ($\lambda = 0$), at $a = 3$ and NFE $= 128$ (lower is better).}
    \label{tab:eta_eq_lambda_qm9}
    \begin{sc}
    \begin{small}
    \begin{tabular}{lcccccc}
        \toprule
        & \multicolumn{2}{c}{FCD} & \multicolumn{2}{c}{NSPDK ($\times 10^{-3}$)} & \multicolumn{2}{c}{Invalid (\%)} \\
        \cmidrule(lr){2-3} \cmidrule(lr){4-5} \cmidrule(lr){6-7}
        $\eta$ & $\lambda = \eta$ & $\lambda = 0$ & $\lambda = \eta$ & $\lambda = 0$ & $\lambda = \eta$ & $\lambda = 0$ \\
        \midrule
        0.05 & 0.157 & 0.146 & 0.4 & 0.279 & 0.10 & 0.05 \\
        0.25 & 0.344 & 0.220 & 0.7 & 0.489 & 0.00 & 0.01 \\
        0.5  & 0.654 & 0.377 & 1.3 & 0.777 & 0.00 & 0.01 \\
        0.75 & 0.918 & 0.534 & 1.8 & 1.047 & 0.00 & 0.00 \\
        1    & 1.154 & 0.569 & 2.3 & 1.251 & 0.00 & 0.02 \\
        \bottomrule
    \end{tabular}
    \end{small}
    \end{sc}
\end{table}

\end{document}